\documentclass[10pt,letterpaper]{article}
\usepackage{w4mem}

\title{\WMname: Relevance, Reliability, and Timing\\
  for Long-Horizon Video World Memory}
\author{Bonan Ding\textsuperscript{1}, Abdelrahman M Shaker\textsuperscript{1},
  Mubarak Shah\textsuperscript{2}, Salman Khan\textsuperscript{1},
  Fahad Shahbaz Khan\textsuperscript{1,3}}
\newcommand{\affiliations}{%
  \textsuperscript{1}Mohamed bin Zayed University of Artificial Intelligence, UAE\\
  \textsuperscript{2}University of Central Florida, USA\qquad
  \textsuperscript{3}Link\"{o}ping University, Sweden}

\newcommand{\projectlink}{https://tldbn.github.io/W4Mem-page/}
\newcommand{\codelink}{https://github.com/TLDBN/W4Mem}

\hypersetup{
  pdftitle={W\unichar{8308}Mem: Relevance, Reliability, and Timing for Long-Horizon Video World Memory},
  pdfauthor={Bonan Ding, Abdelrahman M Shaker, Mubarak Shah, Salman Khan, Fahad Shahbaz Khan},
  pdfsubject={Long-horizon video world memory},
  pdfkeywords={video world models, memory, retrieval, diffusion, video generation}
}

\begin{document}
\maketitle
\begin{abstract}
Video world models can generate realistic short sequences. However, they often lose scene identity as observations leave the local context and generation errors accumulate. We argue that effective long-horizon memory is not only a storage problem, since its utility depends on which observations are retrieved, how reliable the memory is, and when it is read during denoising. We introduce W$^4$Mem, a memory framework that collectively addresses these three factors through Role-factorized Retrieval, Diffused Memory Conditioning, and Denoising-Stage Routing. W$^4$Mem retrieves stable anchors, target-view revisits, and complementary views, and combines them with role and target-relative geometry. During training, our Diffused Memory Conditioning trains the model to use memories with query-dependent fidelity without expensive autoregressive rollouts. Denoising-Stage Routing allocates memory roles across denoising stages, reducing unnecessary computation. With the same backbone and memory budget as the baseline, our W$^4$Mem reduces MSE by 36.1\%, LPIPS by 35.6\%, and FID by 82.0\%, while improving PSNR by 3.68 dB over Minecraft 500-frame rollouts. It also reduces inference time by 23.5\% and peak memory of the GPU by 36.9\%. On 300-frame forward-and-return RealEstate10K trajectories, W$^4$Mem also improves long-horizon scene consistency. Our results show that long-horizon world modeling benefits from jointly controlling memory relevance, reliability, and timing.
\end{abstract}

\begingroup
\setlength{\intextsep}{7pt}
\begin{figure}[H]
\centering
\includegraphics[width=0.94\textwidth]{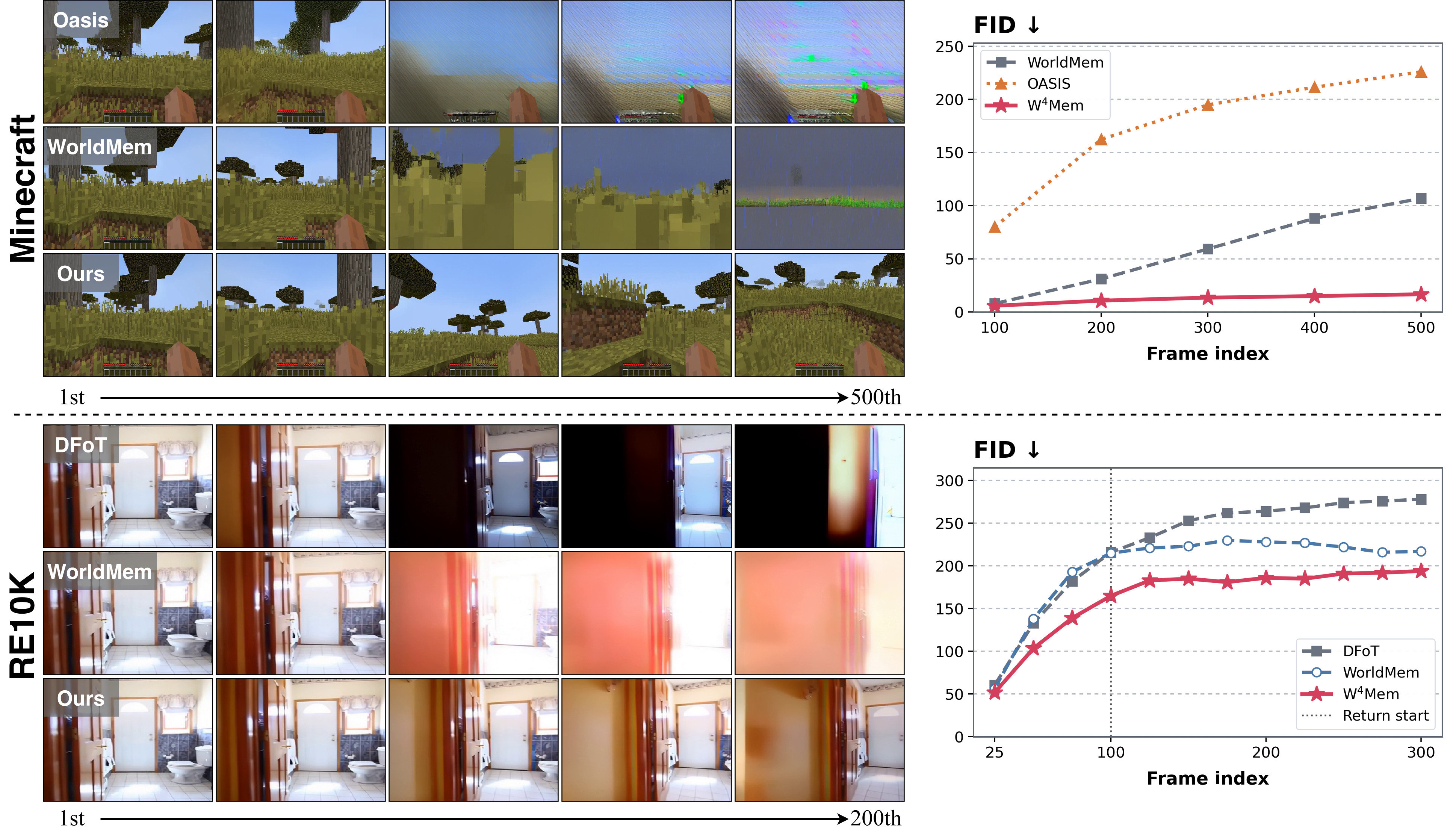}
\caption{
\textbf{W$^4$Mem preserves scene identity over long rollouts and revisiting.}
In Minecraft (top), Oasis~\citep{decart2024oasis} and WorldMem~\citep{xiao2025worldmem} tend to accumulate artifacts or lose the structure of previously seen scenes and objects, while our W$^4$Mem maintains consistency with earlier observations throughout the 500-frame rollout.
On RealEstate10K (bottom), when the camera returns to previous viewpoints, W$^4$Mem recovers the scene's appearance and layout more accurately, whereas DFoT~\citep{song2025history} and WorldMem exhibit increasing drift. The FID curves on the right show that the quality gap expands as the rollout continues.
}
\label{fig:teaser}
\end{figure}
\endgroup

\clearpage
\section{Introduction}
\label{sec:introduction}

Video world models aim to turn generative video models into interactive simulators. Conditioned on previous observations and control signals, they predict how the world should appear in the next time step~\citep{bruce2024genie,alonso2024diamond,valevski2025gamen,decart2024oasis}. Recent diffusion formulations make it possible to roll such models forward beyond a fixed prediction horizon~\citep{chen2024diffusionforcing}, but generating a longer sequence does not necessarily preserve the world it depicts. When the camera returns to a visited location, the model should recover the established scene rather than generate a plausible replacement. Long-horizon world modeling, therefore, requires more than realistic successive frames. It requires scene appearance and geometry to remain consistent with observations made much earlier in the rollout.

Maintaining scene identity is difficult for two related reasons. First, the local context is limited, so observations that establish a scene's identity eventually leave the conditioning window, even though they may be needed again later~\citep{xiao2025worldmem,wu2025spatialmemory,wei2026geometry}. Second, the model feeds its own predictions back into the context. Small errors in generated frames carry over to later predictions and build up over time~\citep{chen2024diffusionforcing,chen2025vrag,huang2026live}. Meanwhile, earlier observations leave the context window, so the model has to rely more on its own imperfect predictions. Keeping older observations available can help limit this drift, but they need to be relevant to the current view and reliable enough to guide generation.

Recent memory-augmented methods use retrieved frames or persistent spatial representations as memory to retain information beyond the local window~\citep{xiao2025worldmem,wu2025spatialmemory,hong2025relic,yang2026decmem}. However, access to a longer history does not by itself tell the model how to use a limited set of memory frames.
An early observation gives the model a reference for scene identity. Revisits help recover content in the current view, whereas other viewpoints supply complementary geometric evidence. Selecting useful frames is not enough, a memory-based model trained on clean observations must later work with generated frames that may contain errors. A frame's usefulness can also change over the course of denoising. We treat these as three points, namely relevance, reliability, and timing. We ask \emph{which frames to retrieve}, \emph{what fidelity to use during training}, and \emph{when to read them}.

To address these limitations, we introduce W$^4$Mem to control how past frames are selected and used as memory.  For relevance, we separate the memory into anchors, revisits, and complementary views. Anchors from the input observed prefix provide a stable reference for scene appearance and layout. For the target, \textit{revisits} offer the best coverage of view, while \textit{complementary views} supply more observations from other viewpoints that can reveal details the revisits miss.
All memories are combined by a unified reader with role and geometry information. Learned role embeddings distinguish the memory roles, while target-relative camera geometry helps align each frame with the target view.
For reliability, we propose diffused memory conditioning to enable the model to learn to use imperfectly generated memory. During training, we corrupt active memory latents through the model's forward diffusion process, with noise levels conditioned on the target query's denoising condition. The model learns to use memory of varying fidelity without autoregressive training rollouts.
For timing, the denoising-stage routing controls when each role is read. It follows a coarse-to-fine prior that anchors are used at high noise, complementary views at low noise, and revisits throughout denoising. Training and inference use the same routing threshold. For each target set, we make a single routing decision based on the mean target timestep. At inference, the active memory roles depend on the current denoising timestep. This lets the model use each role at the intended stage and saves computation at inference by skipping inactive memory streams. These three parts correspond to which memory is relevant, what fidelity it has, and when it should be used.

Experiments on Minecraft and RealEstate10K, examples in Figure~\ref{fig:teaser}, demonstrate improved generation quality and scene consistency over long-horizon rollouts. With the same backbone and memory budget as baseline~\citep{xiao2025worldmem}, our method reduces MSE by 36.1\%, LPIPS by 35.6\%, FID by 82.0\%, and improves PSNR by 3.68 dB on the Minecraft benchmark. W$^4$Mem also reduces 23.5\% inference time and 36.9\% peak GPU memory use. Our main contributions are as follows:
\begin{itemize}[leftmargin=*,itemsep=1.8pt,topsep=2pt]
    \item \textbf{Memory relevance.} We show that historical observations play distinct functional roles: stable scene anchors, target-view revisits, and complementary geometric evidence. We thus introduce role-factorized retrieval and a unified role- and geometry-aware reader preserving these distinctions.
    \item \textbf{Memory reliability.} We identify a train–inference mismatch caused by clean training memories versus imperfect generated histories. We propose query-conditioned diffusion corruption to expose the denoiser to a controllable range of memory fidelity.
    \item \textbf{Memory timing.} We show that the utility of different memory roles varies across denoising stages, and exploit this structure through stage-aware routing that simultaneously reduces memory-attention computation and improves long-horizon quality.
    \item \textbf{Long-horizon evaluation.} We demonstrate improved scene consistency over 500-frame Minecraft rollouts and 300-frame forward-and-return RealEstate10K trajectories under matched backbone and memory budgets.
\end{itemize}

\section{Related Work}

\noindent \textbf{Long-horizon video world models.}
Interactive video generators have been developed through latent-action models, diffusion world models, and real-time neural game engines~\citep{bruce2024genie,alonso2024diamond,valevski2025gamen,decart2024oasis}.
Diffusion Forcing samples a noise level independently for each sequence token during causal training. The model can then generate sequences longer than local context in training~\citep{chen2024diffusionforcing}. Other recent methods change the generator or its training distribution to make long rollouts more stable.
LongLive~\citep{yang2026longlive} trains model with a teacher supervising each short clip on its own long-horizon rollouts. LIVE~\citep{huang2026live} enforces cycle consistency by reconstructing the starting frames from reversed trajectory.
RELIC~\citep{hong2025relic} uses memory-efficient self-forcing~\citep{huang2025selfforcing} to distill a long-horizon generation teacher model into a causal student model.
AlayaWorld~\citep{alaya2026alayaworld} use autoregressive distillation with corrupted histories and rollout residuals.
These methods close the train–inference gap by generating real rollouts during training. Our method instead corrupts ground-truth memory with the model's own forward-diffusion process, covering a similar fidelity range without the computation cost of actual rollouts.

\noindent \textbf{Memory for video world models.} Memory-based video world models differ in the representation of memory they maintain from past observations.
Spatial-based methods produce persistent 3D structures or geometric caches~\citep{wu2025spatialmemory,wang2026latentspatial}, while frame-based methods~\citep{yu2025context} retain visual detail directly.
WorldMem~\citep{xiao2025worldmem} retrieves past frames based on view overlap and temporal distance.
DecMem~\citep{yang2026decmem} divides latent memory into sparse global and anchored local components.
MemLearner~\citep{yu2026memlearner} introduces learnable query tokens to extract relevant information from historical context.
GIM-World~\citep{wei2026geometry} compresses variable-length history into a fixed number of geometry-aware memory tokens.
Matrix-Game 3.5~\citep{qian2026matrix35} maintains a geometry-aware 3D patch memory, while ReWorld~\citep{chen2026reworld} uses a bounded KV cache together with a pose-indexed memory bank.
These methods improve how long memory are represented or queried. W$^4$Mem keeps past frames as memory and instead focuses on how a fixed memory budget is used during diffusion generation. We separate memories by their role for the current target, vary memory fidelity during training, and control when each role is read during denoising. Our focus is on relevance, reliability and timing rather than introducing another persistent or compressed memory representation.

\section{Method}
\label{sec:method}
\suppressfloats[t]

\begin{figure}[t]
\centering
\includegraphics[width=\textwidth]{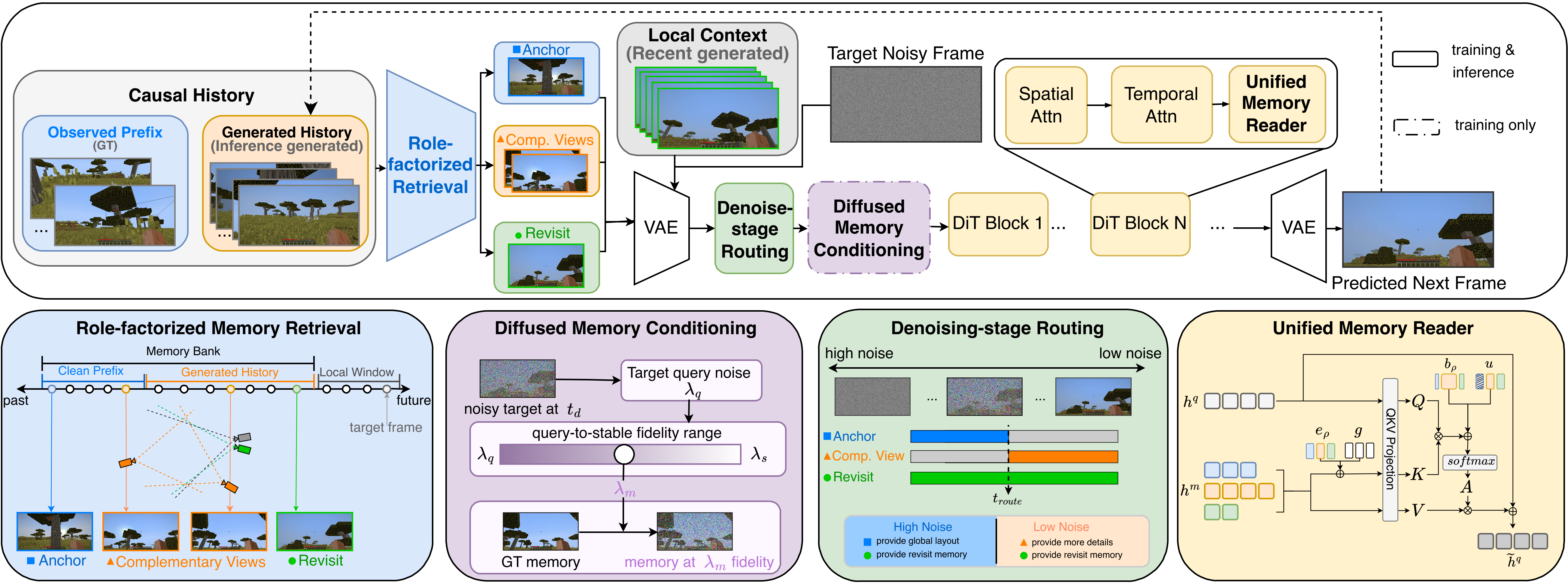}
\caption{
\textbf{Overview of W$^4$Mem.}
W$^4$Mem organizes memory use around relevance, reliability, and timing. \textit{Role-factorized retrieval} first retrieves anchors, complementary views, and revisits from the causal history. At each denoising step, \textit{denoise-stage routing} selects the active memory roles, while \textit{diffused memory conditioning} varies their fidelity during training according to the target noise level. In each DiT block, target tokens attend to active memory tokens through a \textit{unified memory reader} whose keys combine role identity and target-relative geometry.
}
\label{fig:overview}
\end{figure}

Given a target query frame for denoising and its causal history, W$^4$Mem constructs a bounded frame memory and injects it into every DiT block through a shared target-to-memory reader, as shown in Figure~\ref{fig:overview}.
We organize the method around three factors that affect memory use under a fixed budget, namely relevance, reliability, and timing.
Section~\ref{sec:roles} retrieves past frames according to the evidence they provide for the target.
Section~\ref{sec:dmc} varies the fidelity of memory seen during training, and Section~\ref{sec:routing} controls when each memory role is read during denoising. Section~\ref{sec:reader} then describes a unified memory reader that integrates all memories with role identity and target-relative geometry.

\paragraph{Preliminaries.}
Let $o_i$, $a_i$, and $p_i$ denote the observation, action, and known camera pose at frame index $i$, and let $z_i=E(o_i)$ be its frozen-VAE latent. We use $L_{\mathrm{loc}}$ throughout to denote the \emph{local context window} length. A training target set is $\mathcal T=\{n,\ldots,n+L_{\mathrm{loc}}-1\}$, while inference uses a sliding window of $L_{\mathrm{loc}}$ frames~\citep{xiao2025worldmem}. Under the Diffusion-Forcing objective~\citep{chen2024diffusionforcing}, each target receives an independent timestep $t_i\in\{0,\ldots,T-1\}$ and noise $\epsilon_i\sim\mathcal N(\mathbf 0,\mathbf I)$, giving
$z_i^{(t_i)}=\sqrt{\bar\alpha_{t_i}}z_i+\sqrt{1-\bar\alpha_{t_i}}\epsilon_i$
and velocity target
$\nu_i=\sqrt{\bar\alpha_{t_i}}\epsilon_i-\sqrt{1-\bar\alpha_{t_i}}z_i$.
The history before the target set is $\mathcal H_n=\{(\hat z_j,p_j,j):0\le j<n\}$, where $\hat z_j$ is an encoded ground-truth observation during training or a completed prediction during inference.
The retriever selects $\mathcal M_n=\mathcal R(\mathcal H_n;{p_i}_{i\in\mathcal T})$ from this history and provides it as additional conditioning to the velocity predictor:
\begin{equation}
\mathcal{L}(\theta)=\frac{1}{L_{\mathrm{loc}}}\sum_{i\in\mathcal{T}}w(t_i)\,
\operatorname{MSE}\bigl(\hat\nu_\theta(z_i^{(t_i)},t_i,a_i,p_i,\mathcal M_n),\nu_i\bigr).
\label{eq:velocity_loss}
\end{equation}

\subsection{Relevance: Role-Factorized Retrieval}
\label{sec:roles}
For a target set $\mathcal{T}$, W$^4$Mem retrieves the external memory $M_n$ into three role-specific groups. Anchors \(\mathcal M_n^{\mathrm{anc}}\) are selected from ground truth observed history and provide a stable reference for scene identity. Revisits \(M_n^{\mathrm{rev}}\) cover most of the query view,
while complementary views \(\mathcal M_n^{\mathrm{cv}}\) provide additional evidence from a different camera pose.
The complete memory is:
\begin{equation}
\mathcal M_n = \mathcal M_n^{\mathrm{anc}}
\uplus \mathcal M_n^{\mathrm{cv}} \uplus \mathcal M_n^{\mathrm{rev}},
\end{equation}
where $\uplus$ denotes a role-preserving disjoint union. During training, all three sets are selected from ground-truth history before Diffused Memory Conditioning is applied. At inference, anchors come only from the observed prefix, whereas revisits and complementary views may also come from generated history. The query is the final target frame in $\mathcal T$ during training and the frame currently being generated at inference. Appendix~\ref{app:selection}, Algorithm~\ref{alg:selection} and Algorithm~\ref{alg:selection_train} give the detailed selection rules at inference and during training.

\noindent \textbf{Anchors provide a clean reference for scene identity.} As the rollout grows, recent history increasingly contains generated frames that can drift from the observed scene. We therefore keep a small set of anchors from clean input frames. They provide a stable reference for the world's appearance and global layout. They are selected to cover different camera poses and are fixed during inference, so the model can continue to access the same scene reference throughout the rollout.

\noindent \textbf{Revisits recover content needed by the target view.} Revisits aim to provide most of the revisiting information for the target; they are selected from past frames outside the local context for views that are close to the current camera and overlap the target field of view. We first shortlist candidates by pose similarity and discard those that overlap with the target below a threshold. This follows the view-matching intuition of WorldMem~\citep{xiao2025worldmem}.

\noindent \textbf{Complementary views add pose-diverse evidence.}
A high-overlap revisit is useful for recovering visible content, but it can still contain limited information when the target region was only partially covered or viewed from a similar direction. We therefore reserve part of the memory budget for nearby views with different camera poses. These frames are required to overlap the target or a selected revisit, while pose diversity encourages them to contribute different geometric evidence. Exact overlap tests, sampling grids, and thresholds are given in Appendix~\ref{app:selection}.

\subsection{Reliability: Diffused Memory Conditioning}
\label{sec:dmc}
Training uses only ground-truth history, whereas inference may retrieve imperfectly generated frames. DMC narrows this gap by varying the fidelity of active memory latents with the same forward diffusion process used for the targets. A noisy target pack is paired with a broad range of memory qualities; as the targets become cleaner, this range narrows toward higher-fidelity memory.

Let $\lambda(t)=\log\bar{\alpha}_t-\log(1-\bar{\alpha}_t) $ denote the log-SNR schedule. We define $\lambda_q=\max_{i\in \mathcal T}\lambda(t_i)$ as the log-SNR of the cleanest target in the pack and \(\lambda_s=\lambda(t_s)\) as the stabilization level used at inference. For each active memory frame \(j\),
\begin{equation}
\begin{aligned}
\label{eq:dmc}
\widetilde{\lambda}_j &\sim \mathcal{U}\!\left[ \lambda_q,\, \max(\lambda_q,\lambda_s) \right], \qquad \widetilde{t}_j = \arg\min_{t\in\{0,\ldots,T-1\}} \left|\lambda(t)-\widetilde{\lambda}_j\right|, \\ (z_j^{\mathrm{in}},t_j^{\mathrm{in}}) &=
\begin{cases}
\left(\sqrt{\bar{\alpha}_{t_s}}\,\hat z_j,\;t_s\right), & \xi_j=1,\\[2mm] \left( \sqrt{\bar{\alpha}_{\widetilde t_j}}\,\hat z_j+ \sqrt{1-\bar{\alpha}_{\widetilde t_j}}\,\epsilon_j,\; \widetilde t_j \right), & \xi_j=0,
\end{cases} \end{aligned}
\end{equation}

where \(\epsilon_j\sim\mathcal{N}(0,I)\) and
\(\xi_j\sim\mathrm{Bernoulli}(p_{\mathrm{stab}})\). When \(\lambda_q>\lambda_s\), the sampling interval collapses to \(\lambda_q\).
The stabilized branch matches the deterministic memory transformation used during inference. The diffused branch provides a simple way to simulate the generated imperfect memory during training time, rather than a heavy model to generate autoregressive rollouts. The frame’s camera pose, temporal index, and role label remain unchanged. After this transformation, each active memory in \(M_n\) contains \((z_j^{\mathrm{in}},t_j^{\mathrm{in}})\) together with those unchanged attributes, and the resulting \(M_n\) is passed to the DiT in Eq.~\eqref{eq:velocity_loss}. Memory frames receive no separate denoising loss, so the reader is trained only through its contribution to the target prediction \(\hat\nu_\theta\). At inference, every active memory uses the stabilized branch.

\subsection{Timing: Denoising-Stage Routing}
\label{sec:routing}

Denoising provides a natural coarse-to-fine axis for allocating memory. At high noise levels, anchors provide clean observations that establish the world’s appearance and global layout. As denoising progresses, complementary views contribute additional geometric evidence and refine viewpoint-dependent details. Revisits remain active throughout because their overlap with the target view makes them directly relevant at every stage of prediction. Let $t_{\mathrm{route}}\in[0,T)$ be the stage boundary and let $\bar t$ denote the query noise level, the mean target timestep during training and the current DDIM timestep at inference. Routing depends on this query level, not on the sampled memory corruption in Eq.~\eqref{eq:dmc}:
\begin{equation}
c=\mathbf{1}[\bar t\ge t_{\mathrm{route}}],
\qquad
(\gamma_{\mathrm{anc}}(c),\gamma_{\mathrm{cv}}(c),\gamma_{\mathrm{rev}}(c))=(c,1-c,1).
\label{eq:routing}
\end{equation}
Thus $c=1$ activates anchors and revisits at high noise, whereas $c=0$ activates complementary views and revisits at low noise. Training and inference use the same gates. At inference, inactive memory streams are excluded before the DiT forward pass, so their key and value are never computed. The denoising-stage routing therefore controls both the memory evidence accessible to the model and the computational cost of memory attention at each denoising stage.

\subsection{A Shared Role- and Geometry-Aware Reader}
\label{sec:reader}

Within each DiT block, the three memory roles share one reader. For each active memory frame $j$, the memory stream is initialized from $z_j^{\mathrm{in}}$ in Eq.~\eqref{eq:dmc}, while $t_j^{\mathrm{in}}$ conditions its AdaLN layers. We denote memory token $\ell$ at the current block by $h^m_{j\ell}$ and target token $u$ of frame $i$ by $h^q_{iu}$. Learned role embeddings distinguish why each memory frame was selected, while target-relative camera geometry describes its pose with respect to the target. Memory tokens provide conditioning only, they are neither denoised nor directly included in the prediction loss.

Camera geometry is encoded relative to each target frame. Given the camera-to-world transformation matrices $\mathbf C_i$ and $\mathbf C_j$, we define the relative transform from memory camera $j$ to target camera $i$ as $\mathbf C_{i\leftarrow j}=\mathbf C_i^{-1}\mathbf C_j$, with rotation $\mathbf R_{i\leftarrow j}$ and translation $\mathbf c_{i\leftarrow j}$.
Let \(d_\ell^{\mathrm{cam}}\) be the unit camera ray through the center of memory patch $\ell$, computed from the camera intrinsics. Its direction in the target-camera coordinate system and its six-dimensional Plücker feature are
\begin{equation}
d_{ij\ell}=\operatorname{normalize}(\mathbf R_{i\leftarrow j} d^{\mathrm{cam}}_{\ell}),
\qquad
g_{ij\ell}=[\,c_{i\leftarrow j}\times d_{ij\ell}; d_{ij\ell}\,]\in\mathbb{R}^6.
\label{eq:reader_geometry}
\end{equation}

For target token $\mathbf h^{\mathrm q}_{iu}$ and memory token $\mathbf h^{\mathrm m}_{j\ell}$ with role $\rho(j)$, each attention head forms
\begin{equation}
\begin{aligned}
Q_{iu} &= W_Q h^q_{iu}, \qquad
K_{ij\ell}
= W_K\!\left(
h^m_{j\ell}+e_{\rho(j)}+W_g g_{ij\ell}
\right), \qquad
V_{j\ell}=W_V h^m_{j\ell},\\
A_{iu,j\ell}
&=
\operatorname{softmax}_{j,\ell}\!\left(
\frac{Q_{iu}^{\top}K_{ij\ell}}{\sqrt{d_h}}
+b_{\rho(j)}+\mu_j
\right),
\qquad
O_{iu}
=
\sum_{j,\ell}A_{iu,j\ell}V_{j\ell}.
\end{aligned}
\label{eq:reader_attention}
\end{equation}
where $e_{\rho}$ is learned role embedding, $W_g$ projects the geometry. We use $b_{\rho}=-\log(\max(n_{\rho},1))$ to correct for the number $n_{\rho}$ of active frames assigned to role ${\rho}$, while $\mu=-\infty$ masks an unfilled memory slot. The head outputs are concatenated, projected, and used to update only the target stream.

\subsection{Training and Autoregressive Inference}
\label{sec:execution}
During training, W$^4$Mem retrieves a role-factorized memory set for each target set, applies denoising-stage routing, and presents active memory through one of the two branches in Eq.~\eqref{eq:dmc}.
The unified memory reader then uses these memories to condition target denoising, and the model is optimized with the target velocity loss. As a training augmentation, with probability $p_{\mathrm{sel}}$, the selected frames are replaced by randomly sampled causal frames while retaining their role embeddings. This encourages the reader to rely on frame content and camera geometry rather than the role embeddings alone.

At inference, the observed prefix initializes the memory bank, and anchors are selected once and fixed throughout the rollout. Revisit and complementary-view memories are retrieved from the updated bank before generating each frame, then held fixed throughout that frame’s denoising trajectory. Completed predictions become part of the history for subsequent retrieval.

\section{Experiments}
\label{sec:experiments}

\subsection{Experimental Setup}

\paragraph{Benchmarks.} Following the baseline method WorldMem~\citep{xiao2025worldmem}, we evaluate 300 samples from the MineDojo test set~\citep{fan2022minedojo}. Each sample provides 600 observed frames as context, followed by a 500-frame autoregressive rollout. For the RealEstate10K dataset~\citep{zhou2018stereomagnification}, we follow the baseline setting and build a new long-horizon loop from each of the 200-frame test trajectories, yielding 100 samples.
The first 100 ground-truth frames are used as context. The model then generates 100 frames forward along the remaining camera trajectory and another 200 frames along the reversed trajectory, returning to the initial camera position. This produces a 300-frame loop that tests whether the model can recover earlier scenes after leaving the local context.

\paragraph{Baselines and metrics.} All methods use the same dataset-specific evaluation protocol, using the reproduction settings in Appendix~\ref{app:experimental_details}, with results averaged over two evaluation seeds. WorldMem~\citep{xiao2025worldmem} is our baseline on both datasets. For comparison, we also evaluate Oasis~\citep{decart2024oasis}, Matrix-Game~2.0~\citep{he2025matrix}, and DecMem~\citep{yang2026decmem} on Minecraft, and DFoT~\citep{song2025history}, Geometry Forcing~\citep{wu2025geometryforcing}, and VMem~\citep{li2025vmem} on RealEstate10K. We report MSE, PSNR, and LPIPS~\citep{zhang2018lpips} on both datasets, pooled FID~\citep{heusel2017fid} for distributional quality, and SSIM~\citep{wang2004image} on RealEstate10K. Minecraft FID pools all 150,000 frames.

\paragraph{Implementation details.}
For a fair comparison, W$^4$Mem and WorldMem use the same backbone, Oasis on Minecraft and DFoT on RealEstate10K, and share the frozen VAE and an 8-frame local context window. We retrain WorldMem on both datasets, on Minecraft with the authors' official code, and on RealEstate10K with our reimplementation, since no official implementation is released. We also match the memory budget and DDIM step count: 8 memory frames and 20 steps on Minecraft, and 4 memory frames and 50 steps on RealEstate10K. W$^4$Mem divides each budget among anchors, complementary views, and revisits: $(2,4,2)$ on Minecraft and $(1,2,1)$ on RealEstate10K, full configuration shown in Table~\ref{tab:settings}. On each dataset, both methods are initialized from the same pretrained backbone weights and trained with 200k steps with global batch size 128 on 8 H200 GPUs, with the optimizer settings in Appendix~\ref{app:architecture}.

\begin{table}[ht]
\renewcommand{\arraystretch}{1.25}
\captionsetup{width=0.70\textwidth}
\caption{\textbf{Comparison results on Minecraft}. Over 500 generated frames, averaged over 300 test samples with 2 seeds. FID is pooled over all 150,000 generated frames. Best values are bolded.}
\label{tab:minecraft_main}
\centering
\small
\setlength{\tabcolsep}{4pt}
\begin{tabularx}{0.70\textwidth}{l*{4}{>{\centering\arraybackslash}X}}
\toprule
Method & MSE $\downarrow$ & PSNR $\uparrow$ & LPIPS $\downarrow$ & FID $\downarrow$ \\
\midrule
Oasis~\citep{decart2024oasis} & 0.1333 & 10.83 & 0.6884 & 148.90 \\
Matrix-Game 2.0~\citep{he2025matrix} & 0.2069 & 8.32 & 0.6726 & 123.02 \\
DecMem~\citep{yang2026decmem} & 0.0327 & 20.66 & 0.2839 & 23.64 \\
WorldMem~\citep{xiao2025worldmem} & 0.0479 & 18.97 & 0.4074 & 50.25 \\
\rowcolor{oursrow}\textbf{W$^4$Mem (Ours)} & \textbf{0.0306} & \textbf{22.65} & \textbf{0.2624} & \textbf{9.02} \\
\bottomrule
\end{tabularx}
\end{table}

\subsection{Long-Horizon Results on Minecraft}

\begin{figure}[!t]
\centering
\includegraphics[width=\textwidth]{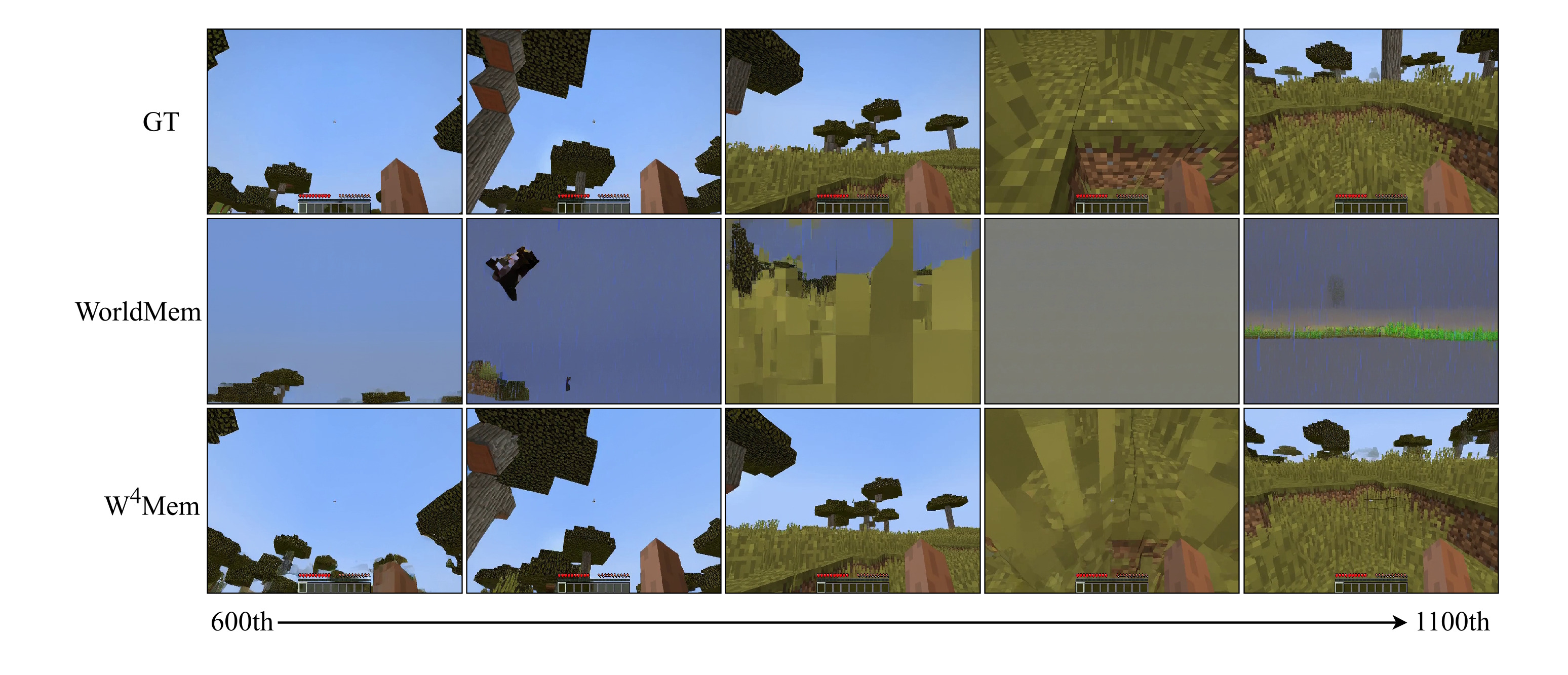}
\caption{
\textbf{Qualitative Comparison Results on Minecraft.} Starting from the same 600-frame observed context, WorldMem and W$^4$Mem generate the next 500 frames. WorldMem progressively loses the established terrain, tree line, and block geometry, whereas W$^4$Mem remains consistent with the ground-truth scene throughout the rollout. Additional results are presented in Appendix~\ref{app:qualitative}.
}
\label{fig:minecraft_qualitative_500}
\end{figure}

\begin{figure}[!t]
\centering
\includegraphics[width=0.98\textwidth]{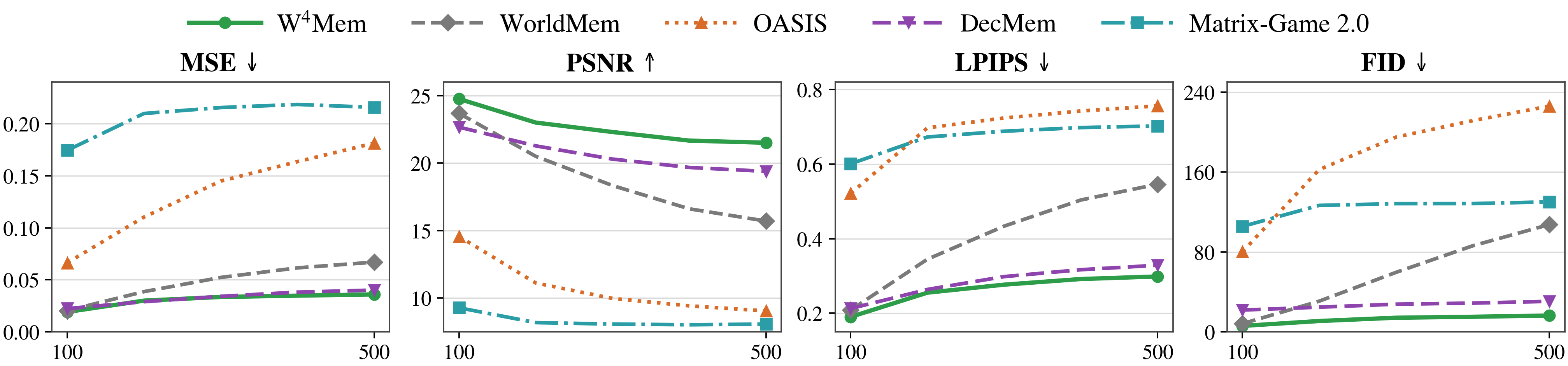}
\caption{\textbf{Long-horizon Comparison Results on Minecraft.}
We evaluate five consecutive 100-frame bins over a 500-frame rollout. Lower is better for all metrics except PSNR.}
\label{fig:minecraft_horizon}
\end{figure}

\paragraph{Main Results.}
Table~\ref{tab:minecraft_main} reports results over 500 generated Minecraft frames. W$^4$Mem achieves the best values across all four metrics. Relative to WorldMem, it reduces MSE by 36.1\%, LPIPS by 35.6\%, and FID by 82.0\%, and increases PSNR by 3.68 dB. Compared with DecMem, the corresponding reductions are 6.4\%, 7.6\%, and 61.8\%, with a 1.99 dB PSNR gain. The FID reduction indicates better frame-level distributional quality across the long rollout. With the same backbone, local context window, DDIM schedule, and memory budget, the improvements mainly came from the design of W$^4$Mem's selection, presentation, and memory reads.

We also halve the memory budget to four frames for both methods in Table~\ref{tab:memory_budget}. The FID of WorldMem increases from 50.25 to 84.57, while that of W$^4$Mem only increases from 9.02 to 10.78. With four frames, W$^4$Mem even outperforms WorldMem with eight frames on all four metrics.

W$^4$Mem also improves inference efficiency. It generates each frame in \textbf{1.37~s} with \textbf{6.18~GB} of peak VRAM, compared with 1.79~s and 9.79~GB for WorldMem, corresponding to reductions of \textbf{23.5\%} in inference time and \textbf{36.9\%} in VRAM. By reading only the active memory roles at denoising stage, routing reduces memory-attention computation. W$^4$Mem therefore achieves higher generation quality with lower computation.

\paragraph{Long-horizon stability.}
Figure~\ref{fig:minecraft_horizon} shows that W$^4$Mem's advantage becomes increasingly pronounced later in the rollout. From the first to the final 100-frame bin, its MSE only increases from 0.019 to 0.035 (\textbf{1.9$\times$}), while its FID increases from 5.87 to 16.27 (\textbf{2.8$\times$}). Over the same horizon, WorldMem's MSE and FID increase by 3.3$\times$ and 13.3$\times$, respectively. Although the two methods have similar MSE at the beginning of long-horizon generation, their errors diverge substantially at the end, reaching 0.035 for W$^4$Mem and 0.066 for WorldMem. The widening gap shows that W$^4$Mem limits degradation over the long rollout, rather than only improving the first generated frames.

\paragraph{Revisit consistency.}
We further test whether W$^4$Mem recovers the same content when the camera returns to a viewpoint previously seen. Each generated frame is paired with an earlier frame of high FOV overlap, taken from the generation or the ground truth, and we compare each pair with Inception-feature cosine similarity and LPIPS in Appendix~\ref{app:quantitative}. At an FOV overlap threshold of 0.8, W$^4$Mem improves RC$_{\text{self}}$ from 0.758 to 0.892 and RC$_{\text{GT}}$ from 0.718 to 0.853 over WorldMem, and reduces LPIPS$_{\text{self}}$ from 0.417 to 0.253 and LPIPS$_{\text{GT}}$ from 0.491 to 0.317, shown in Table~\ref{tab:revisit_consistency}.

\paragraph{Qualitative results on Minecraft.}
Figure~\ref{fig:minecraft_qualitative_500} and Appendix~\ref{app:qualitative} shows the same trend as the quantitative results. W$^4$Mem preserves scenes and objects better than the baseline throughout the long-horizon 500-frame rollout. We also extend the rollout horizon to 1,000 frames, as illustrated in Figure~\ref{fig:minecraft_qualitative_1000}. Even at twice the length, the generated scenes retain recognizable world structure.

\subsection{Results on RealEstate10K}

\begin{table}[t]
\renewcommand{\arraystretch}{1.12}
\captionsetup{width=0.82\textwidth}
\caption{\textbf{Comparison results on RealEstate10K.} Over the complete 300-frame generated loop, averaged over 2 evaluation seeds. Best values are bolded.}
\label{tab:re10k_main}
\centering
\small
\setlength{\tabcolsep}{4pt}
\begin{tabularx}{0.82\textwidth}{l*{5}{>{\centering\arraybackslash}X}}
\toprule
Method & MSE $\downarrow$ & PSNR $\uparrow$ & LPIPS $\downarrow$ & SSIM $\uparrow$ & FID $\downarrow$ \\
\midrule
DFoT~\citep{song2025history} & 0.1367 & 9.79 & 0.7210 & 0.2361 & 170.0 \\
Geometry Forcing~\citep{wu2025geometryforcing} & 0.0911 & 10.34 & 0.6276 & 0.2528 & 135.9 \\
VMem~\citep{li2025vmem} & 0.1098 & 10.15 & 0.7202 & 0.2413 & 208.9 \\
WorldMem~\citep{xiao2025worldmem} & 0.1198 & 10.24 & 0.7829 & \textbf{0.2781} & 149.0 \\
\rowcolor{oursrow}\textbf{W$^4$Mem (Ours)}& \textbf{0.0901} & \textbf{11.50} &
\textbf{0.5955} & 0.2728 & \textbf{114.5} \\
\bottomrule
\end{tabularx}
\end{table}

\paragraph{Main Results.}
On the 300-frame RealEstate10K loops benchmark, W$^4$Mem achieves the lowest MSE, LPIPS, and FID and the highest PSNR among the compared methods in Table~\ref{tab:re10k_main}. Compared with baseline WorldMem, MSE drops by 24.8\%, LPIPS by 23.9\%, and FID by 23.2\%, while PSNR rises by 1.26 dB. These results show consistent improvements over the complete 300-frame generation.

\noindent\textbf{Long-horizon return consistency.}
Figure~\ref{fig:re10k_horizon} further shows the performance over the full loop rollout. The model first generates 100 frames forward along the original camera trajectory, and then generates another 200 frames along the reversed trajectory toward the initial camera position. The dotted line marks the beginning of this return phase. After the return begins, W$^4$Mem remains largely stable across all four metrics, with only small changes through the remaining 200 frames. In contrast, the other methods continue to degrade as the rollout proceeds. This suggests that W$^4$Mem can reuse earlier scene information when revisiting previous viewpoints, rather than accumulating additional error during the return trajectory. The qualitative results on RealEstate10K are shown in Appendix~\ref{app:qualitative}.

\begingroup
\setlength{\intextsep}{2pt}
\setlength{\abovecaptionskip}{2pt}
\begin{figure}[H]
\centering
\includegraphics[width=\textwidth]{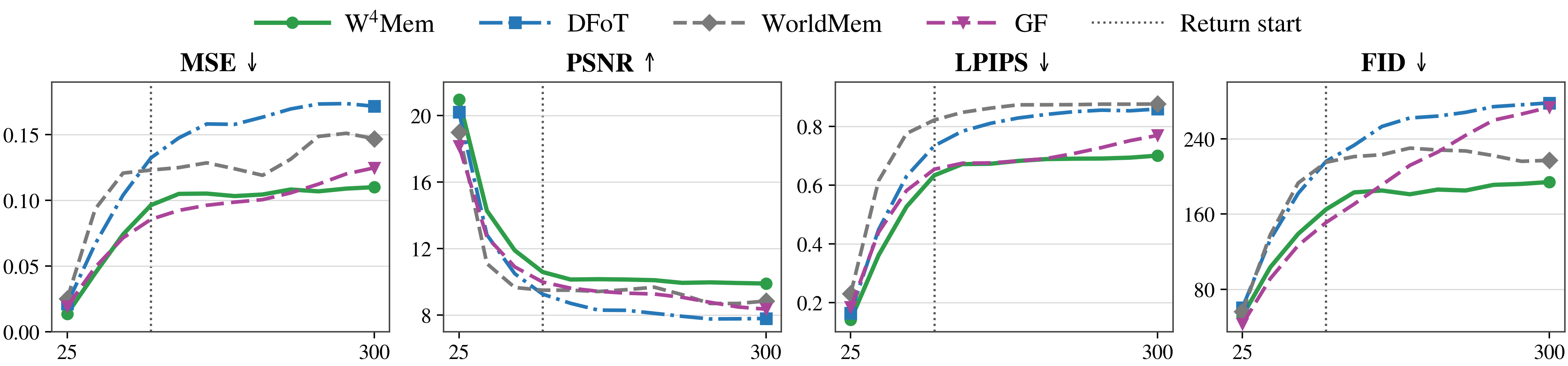}
\caption{\textbf{Long-horizon Comparison Results on RE10K}, metrics over twelve 25-frame bins. The dotted line marks the return phase at generated frame 100; lower is better except PSNR.}
\label{fig:re10k_horizon}

\end{figure}
\endgroup

\subsection{Ablations}
\label{sec:ablations}
\suppressfloats[t]
\setcounter{topnumber}{3}
We start from the baseline and ablate each different component combination to see where the gains come from in Table~\ref{tab:additive_ladder}.
We then examine memory roles, corruption strategies, routing schedules, computation cost, and the observed prefix length in Tables~\ref{tab:ablation_which} to~\ref{tab:prefix}.
\begin{table}[t]
    \renewcommand{\arraystretch}{1.35}
    \centering
    \small
    \captionsetup{skip=8pt}
    \caption{\textbf{Components ablation on Minecraft.}}
    \label{tab:additive_ladder}
    \setlength{\tabcolsep}{12pt}
    \begin{tabular}{lrrrr}
        \toprule
        Configuration
        & MSE $\downarrow$ & PSNR $\uparrow$
        & LPIPS $\downarrow$ & FID $\downarrow$ \\
        \midrule
        Baseline
        & 0.04793 & 18.976 & 0.4074 & 50.25 \\
        + anchors
        & 0.04380 & 19.350 & 0.4180 & 51.80 \\
        + complementary views
        & 0.05050 & 18.700 & 0.3480 & 32.80 \\
        + RFR + unified reader
        & 0.04200 & 20.732 & 0.2930 & 16.20 \\
        + RFR + unified reader + DMC
        & 0.03906 & 21.886 & 0.2745 & 11.05 \\
        \rowcolor{oursrow}+ RFR + unified reader + DMC + routing
        & \textbf{0.03063}& \textbf{22.651} & \textbf{0.2624} & \textbf{9.02} \\
        \bottomrule
    \end{tabular}
\end{table}

\noindent \textbf{Component ablations.}
In Table~\ref{tab:additive_ladder}, adding anchors or complementary views to WorldMem improves some metrics. Anchors lower MSE but slightly worsen LPIPS and FID, while complementary views improve LPIPS and FID at the cost of MSE and PSNR. WorldMem reads every memory frame in the same way, regardless of why it was retrieved, so frames chosen for scene identity or viewpoint diversity can introduce content that does not match the target view. With the unified reader, which introduces role embeddings and target-relative geometry, both roles help: replacing either one with revisits worsens all four metrics as shown in Table~\ref{tab:ablation_which}.
The RFR + unified reader row changes retrieval, role embeddings, geometry keys and count correction together, and Tables~\ref{tab:ablation_which} and~\ref{tab:memsel} isolate the effect of retrieval.
DMC and routing then reduce FID from 16.20 to 11.05 and 9.02. Figure~\ref{fig:minecraft_component_ablation_horizon} also shows the rollout performance of each component ablation.

\begin{table}[t]
\renewcommand{\arraystretch}{1.35}
\centering
\begin{minipage}[t]{0.49\textwidth}
\vspace{0pt}
\captionsetup{skip=6pt,justification=raggedright}\captionof{table}{\textbf{Memory design ablation on Minecraft.}\newline Best are bolded.}
\label{tab:ablation_which}
\centering
\small
\setlength{\tabcolsep}{2pt}
\begin{tabularx}{\linewidth}{l*{4}{>{\centering\arraybackslash}X}}
\toprule
Variant & MSE $\downarrow$ & PSNR $\uparrow$ & LPIPS $\downarrow$ & FID $\downarrow$ \\
\midrule
Revisit only & 0.04364 & 20.776 & 0.3389 & 33.53 \\
Anc.$\to$rev. & 0.03929 & 21.478 & 0.3243 & 12.32 \\
C.v.$\to$rev. & 0.04153 & 21.326 & 0.3017 & 12.38 \\
w/o role emb. & 0.03559 & 21.774 & 0.2787 & 9.21 \\
\rowcolor{oursrow}\textbf{W$^4$Mem (Ours)} & \textbf{0.03063} & \textbf{22.651} & \textbf{0.2624} & \textbf{9.02}\\
\bottomrule
\end{tabularx}
\end{minipage}\hfill
\begin{minipage}[t]{0.49\textwidth}
\vspace{0pt}
\captionsetup{skip=6pt,justification=raggedright}\captionof{table}{\textbf{Memory corruption ablation on Minecraft.}\newline Best are bolded.}
\label{tab:ablation_fidelity}
\renewcommand{\arraystretch}{1.62}
\centering
\small
\setlength{\tabcolsep}{2pt}
\begin{tabularx}{\linewidth}{l*{4}{>{\centering\arraybackslash}X}}
\toprule
Strategy & MSE $\downarrow$ & PSNR $\uparrow$ & LPIPS $\downarrow$ & FID $\downarrow$ \\
\midrule
Shuffled query & 0.03899 & 21.958 & 0.2791 & 9.80 \\
Uniform sample & 0.03874 & 21.465 & 0.3265 & 19.29 \\
w/o DMC & 0.04327 & 21.146 & 0.3683 & 19.74 \\
\rowcolor{oursrow}\textbf{W$^4$Mem (Ours)} & \textbf{0.03063} & \textbf{22.651} & \textbf{0.2624} & \textbf{9.02} \\
\bottomrule
\end{tabularx}
\end{minipage}
\end{table}

\begin{table}[t]
\renewcommand{\arraystretch}{1.35}
\captionsetup{skip=8pt}
\caption{\textbf{Denoising-stage routing ablation and inference cost on Minecraft.} Best are bolded.}
\label{tab:ablation_when}
\label{tab:routing_full}
\centering
\small
\setlength{\tabcolsep}{5pt}
\begin{tabularx}{\textwidth}{ll*{4}{>{\centering\arraybackslash}X}cr}
\toprule
Variant & Route (anc./cv/rev.) & MSE $\downarrow$ & PSNR $\uparrow$ & LPIPS $\downarrow$ & FID $\downarrow$ & \makecell{Memory\\Frames} & s/f $\downarrow$ \\
\midrule
Reversed routing & low/high/all & 0.03568 & 21.252 & 0.3089 & 13.31 & 5 & \textbf{1.37} \\
No-route & all/all/all & 0.03906 & 21.886 & 0.2745 & 11.05 & 8 & 1.70 \\
\rowcolor{oursrow}\textbf{W$^4$Mem (Ours)} & high/low/all & \textbf{0.03063} & \textbf{22.651} & \textbf{0.2624} & \textbf{9.02} & 5 & \textbf{1.37} \\
\bottomrule
\end{tabularx}
\end{table}

\begin{table}[t]
\renewcommand{\arraystretch}{1.25}
\centering
\begin{minipage}[t]{0.49\textwidth}
\vspace{0pt}
\captionsetup{skip=6pt,justification=raggedright}\captionof{table}{\textbf{Memory selection ablation on Minecraft.}\newline Rows below WorldMem keep the full W$^4$Mem reader.\newline Best are bolded.}
\label{tab:memsel}
\centering
\small
\setlength{\tabcolsep}{2pt}
\begin{tabularx}{\linewidth}{l*{4}{>{\centering\arraybackslash}X}}
\toprule
Variant & MSE $\downarrow$ & PSNR $\uparrow$ & LPIPS $\downarrow$ & FID $\downarrow$ \\
\midrule
WorldMem                 & 0.0479          & 18.97          & 0.407          & 50.25         \\
WorldMem sel.            & 0.0481          & 20.30          & 0.340          & 19.42         \\
Rev. in anc. slots       & 0.0386          & 20.77          & 0.267          & 9.46          \\
Rev. in c.v. slots       & \textbf{0.0294} & 22.42          & 0.271          & 12.74         \\
\rowcolor{oursrow}\textbf{W$^4$Mem (Ours)} & 0.0306          & \textbf{22.65} & \textbf{0.262} & \textbf{9.02} \\
\bottomrule
\end{tabularx}
\end{minipage}\hfill
\begin{minipage}[t]{0.49\textwidth}
\vspace{0pt}
\captionsetup{skip=6pt,justification=raggedright}\captionof{table}{\textbf{Computation cost breakdown on Minecraft.}\newline Both methods share the same backbone.\newline Lower is better.}
\label{tab:cost}
\centering
\small
\setlength{\tabcolsep}{2pt}
\begin{tabularx}{\linewidth}{ll*{2}{>{\centering\arraybackslash}X}}
\toprule
Quantity & Unit & WorldMem & W$^4$Mem \\
\midrule
Total time       & s/f      & 1.787 & \textbf{1.374} \\
\quad Backbone   & s/f      & 0.942 & 0.942          \\
\quad Memory     & s/f      & 0.845 & \textbf{0.432} \\
Compute          & TFLOPs/f & 104.0 & \textbf{47.7}  \\
Memory frames    & per step & 8     & \textbf{4.98}  \\
\bottomrule
\end{tabularx}
\end{minipage}
\end{table}

\begin{table}[t]
\renewcommand{\arraystretch}{1.25}
\caption{\textbf{Structured memory corruption on Minecraft.} Structured corruption is blur, photometric drift, affine misalignment, and stale-content patches. Best are bolded.}
\label{tab:struct_corrupt}
\centering
\small
\setlength{\tabcolsep}{2pt}
\begin{tabularx}{\textwidth}{l*{6}{>{\centering\arraybackslash}X}}
\toprule
Training corruption & Gaussian & Structured & MSE $\downarrow$ & PSNR $\uparrow$ & LPIPS $\downarrow$ & FID $\downarrow$ \\
\midrule
No corruption, w/o DMC   & $\times$     & $\times$     & 0.04327          & 21.14          & 0.3683          & 19.74         \\
Structured only          & $\times$     & $\checkmark$ & \textbf{0.02834} & \textbf{22.73} & 0.2622          & 14.22         \\
Gaussian DMC & $\checkmark$ & $\times$     & 0.03063          & 22.65          & 0.2624          & 9.02          \\
Structured + Gaussian DMC    & $\checkmark$ & $\checkmark$ & 0.02950          & 22.66          & \textbf{0.2476} & \textbf{4.54} \\
\bottomrule
\end{tabularx}
\end{table}

\begin{table}[t]
\renewcommand{\arraystretch}{1.25}
\caption{\textbf{Ablation of prefix length on Minecraft.} Both methods see only the last $k$ prefix frames, and $k=600$ is the standard~protocol.}
\label{tab:prefix}
\centering
\small
\setlength{\tabcolsep}{2pt}
\begin{tabularx}{\textwidth}{r*{8}{>{\centering\arraybackslash}X}}
\toprule
 & \multicolumn{4}{c}{WorldMem} & \multicolumn{4}{c}{\textbf{W$^4$Mem (Ours)}} \\
\cmidrule(lr){2-5}\cmidrule(l){6-9}
$k$ & MSE $\downarrow$ & PSNR $\uparrow$ & LPIPS $\downarrow$ & FID $\downarrow$ & MSE $\downarrow$ & PSNR $\uparrow$ & LPIPS $\downarrow$ & FID $\downarrow$ \\
\midrule
8   & 0.0713 & 16.81 & 0.513 & 82.52 & 0.03711 & 21.49 & 0.2991 & 11.50 \\
50  & 0.0647 & 17.34 & 0.490 & 74.34 & 0.03412 & 22.12 & 0.2821 & 10.39 \\
100 & 0.0601 & 17.73 & 0.469 & 68.93 & 0.03320 & 22.21 & 0.2753 & 9.37  \\
300 & 0.0536 & 18.35 & 0.438 & 60.47 & 0.03223 & 22.40 & 0.2729 & 9.42  \\
600 & 0.0479 & 18.97 & 0.407 & 50.25 & 0.03063 & 22.65 & 0.2624 & 9.02  \\
\bottomrule
\end{tabularx}
\end{table}

\paragraph{Role-factorized memory selection.}
We replace anchors or complementary views with revisits in W$^4$Mem. All variants in Table~\ref{tab:ablation_which} keep same memory budget. We replace the two anchors or four complementary views with revisit frames. Replacing anchors increases MSE by 28.3\% and FID by 36.6\%; replacing complementary views increases MSE by 35.6\% and FID by 37.3\%. Removing role embeddings also worsens performance. The \textit{Revisit-only} variant fills all memory with the WorldMem-style selector. Its MSE and FID increase to 0.043 and 33.53. It retains our unified reader and DMC, but removes role embeddings, count correction, and denoising-stage routing.

\paragraph{Selection with a fixed reader.}
The Revisit-only variant also changes the reader, so we retrain the final model with only its memory selection changed and keep the unified reader, role embeddings, count correction, routing, and DMC. In Table~\ref{tab:memsel}, the rest of W$^4$Mem lowers FID from 50.25 to 19.42 even with the WorldMem selector, and our selection further lowers it to 9.02 with 2.4~dB higher PSNR. As anchors are read at high noise where the layout forms, revisits in the anchor slots mainly raise MSE from 0.0306 to 0.0386. As complementary views are read at low noise where details are added, revisits in their slots mainly raise FID from 9.02 to 12.74.

\paragraph{Query-conditioned memory corruption.}
As shown in Table~\ref{tab:ablation_fidelity}, we ablate different memory corruption strategies here. Without DMC, performance increases MSE by 41.3\%, LPIPS by 40.4\% and FID by 118.8\%. We also test two more different noise memory sampling strategies. Shuffling the query bound raises MSE by 27.3\%; keeping the bound but sampling timesteps uniformly raises FID to 19.29. These show that adding noise helps, but we get better results by setting the corruption range relative to the current targets and sampling noise levels in log-SNR space.

\paragraph{Structured memory corruption.}
Gaussian noise does not reproduce the structured errors of generated frames, so we also corrupt memory latents with blur, photometric drift, affine misalignment, and stale-content patches, with severity tied to the query noise level as in DMC. In Table~\ref{tab:struct_corrupt}, structured corruption alone gives the best MSE and PSNR. Adding it to W$^4$Mem lowers FID from 9.02 to 4.54 and LPIPS from 0.2624 to 0.2476, while structured corruption alone only reaches 14.22 FID. The two corruptions are thus complementary, helping pixel accuracy and perceptual quality respectively.

\paragraph{Denoising-stage memory routing.}
In Table~\ref{tab:ablation_when}, we compare our routing schedule with a reversed schedule and a no-routing variant. Both schedules read five memory frames per denoising step on average. Reading anchors at high noise and complementary views at low noise lowers FID from 13.31 to 9.02 compared with the reversed schedule. Removing routing raises MSE by \textbf{27.5\%} and FID by \textbf{22.5\%}, while PSNR drops by 0.77~dB. It requires reading all eight memory frames at every step, increasing runtime from 1.37 to 1.70~s/frame.

\paragraph{Computation cost breakdown.}
In Table~\ref{tab:cost}, both methods spend 0.942~s per frame in the shared backbone. The memory module of W$^4$Mem adds 0.432~s, 31\% of its runtime, against 0.845~s and 47\% for WorldMem, as it reads 4.98 instead of eight memory frames per step and needs 47.7 instead of 104.0 TFLOPs per frame. Most of the remaining time lies in the shared backbone, so faster backbones or samplers are complementary to our design.

\paragraph{Observed prefix length.}
We keep only the last $k \in \{8, 50, 100, 300\}$ of the 600 prefix frames for both methods, with everything else unchanged. In Table~\ref{tab:prefix}, the FID of W$^4$Mem rises only from 9.02 to 11.50 as $k$ drops from 600 to 8, while that of WorldMem rises from 50.25 to 82.52. With eight prefix frames, W$^4$Mem still outperforms WorldMem with the full prefix on all four metrics. Table~\ref{tab:prefix_revisit} in Appendix~\ref{app:quantitative} shows that the self-consistency of W$^4$Mem does not drop, with RC$_{\text{self}}$ between 0.888 and 0.893 for every $k$, while that of WorldMem falls from 0.758 to 0.713. A shorter prefix only gives less ground-truth information about the revisited places.

\section{Conclusion}
\label{sec:discussion}
We proposed W$^4$Mem to improve long-horizon generation in interactive video world models by considering relevance, reliability, and timing in memory use. We select anchors, revisits, and complementary views through role-factorized memory retrieval, then use Denoising-Stage Routing to decide when to read them. The model is trained with Diffused Memory Conditioning, which ties memory corruption to the query's denoising state. On Minecraft and RealEstate10K, W$^4$Mem achieves better results than baseline with the same backbone and memory budget. Dynamic memory routing at different denoising steps also cuts inference time and GPU memory use.
The ablations consistently show gains across all three designs: which memory to use, how to present it during training, and when to read it.
These results show that relevance, reliability, and timing all matter when using memory for long-horizon generation.

\clearpage
\phantomsection\pdfbookmark[1]{Acknowledgment}{acknowledgment}
\section*{Acknowledgment}
The computations were enabled by Berzelius resource provided by the Knut and Alice Wallenberg Foundation at the NSC.

\phantomsection\pdfbookmark[1]{References}{references}
\bibliographystyle{plain}
\bibliography{references}

\clearpage
\appendix
\setcounter{topnumber}{4}
\setcounter{dbltopnumber}{4}
\setcounter{totalnumber}{5}
\raggedbottom
\setlength{\textfloatsep}{12pt plus 2pt minus 2pt}
\setlength{\floatsep}{10pt plus 2pt minus 2pt}
\setlength{\intextsep}{10pt plus 2pt minus 2pt}
\captionsetup{skip=5pt}

\phantomsection\pdfbookmark[1]{Appendix}{appendix-start}
\section*{Appendix}

\section{Experimental Details}
\label{app:experimental_details}

This appendix specifies the evaluation protocols, memory configuration, and nominal cost of denoising-stage routing. The selection rules, memory corruption, and architecture are detailed in Appendices~\ref{app:selection}--\ref{app:architecture}.

\paragraph{Minecraft evaluation.}
Following WorldMem, we evaluate 300 MineDojo test samples at $360\times640$ resolution. Each sample provides 600 observed frames followed by a 500-frame autoregressive rollout. We divide the generated segment into five consecutive 100-frame bins. MSE, PSNR, and LPIPS are evaluated over all 150{,}000 generated frames, and pooled FID is computed from the complete generated-frame population. All reported results are averaged over two evaluation seeds.

\paragraph{RealEstate10K evaluation.}
We construct a long-horizon loop from each of 100 test trajectories at $256\times256$ resolution. The first 100 ground-truth frames of each 200-frame trajectory provide the observed context. The model then generates 100 frames along the remaining forward path and 200 frames along the reversed path back to the initial camera position. Each rollout therefore contains 300 generated frames, divided into twelve 25-frame bins, with the return phase beginning at generated-frame offset 100. We report MSE, PSNR, LPIPS, SSIM, and pooled FID, averaged over two evaluation seeds. Table~\ref{tab:protocol} summarizes the two protocols.

\begin{table}[H]
\caption{Evaluation protocols. Results are averaged over two evaluation seeds.}
\label{tab:protocol}
\centering
\small
\setlength{\tabcolsep}{5pt}
\begin{tabular}{lll}
\toprule
Protocol quantity & Minecraft & RealEstate10K \\
\midrule
Evaluation units & 300 test samples & 100 test trajectories \\
Frame resolution & $360\times640$ & $256\times256$ \\
Observed context frames & 600 & 100 \\
Generated frames per unit & 500 & 300 (100 forward + 200 return) \\
Horizon bins & $5\times100$ frames & $12\times25$ frames \\
Paired metrics & MSE, PSNR, LPIPS & MSE, PSNR, LPIPS, SSIM \\
Distributional metric & pooled FID & pooled FID \\
\bottomrule
\end{tabular}
\end{table}

\paragraph{Training and memory configuration.}
Table~\ref{tab:settings} lists the settings for each backbone. The external-memory budget is eight frames on Minecraft and four on RealEstate10K, allocated as $(2,4,2)$ and $(1,2,1)$ anchors, complementary views, and revisits, respectively. Both datasets use a separate eight-frame local context window. Appendix~\ref{app:architecture} gives the
optimization details.

\paragraph{Reproduction of comparison methods.}
\label{app:comparison_configuration}
All models are evaluated on the same test samples, observed prefixes, action or camera trajectories, rollout lengths, and metric aggregation protocol for each dataset. We use architecture-specific settings for local context and memory access, expressed in the units used by each model. For DecMem on Minecraft, we set the short-term memory (STM) window to 6 and retrieve the top-27 memory tiles. For Geometry Forcing on RealEstate10K, each prediction uses 11 past frames plus one target frame. W$^4$Mem and WorldMem use an eight-frame local window on both datasets, with external-memory budgets of eight frames on Minecraft and four frames on RealEstate10K. Matrix-Game~2.0 follows the same Minecraft evaluation protocol. For DFoT, Geometry Forcing, and VMem, we use their official RealEstate10K checkpoints and run them on our loop protocol with their default camera conditioning and sampler settings.

\begin{table}[t]
\caption{\textbf{Memory, diffusion, and sampling configurations.} Budgets specify the maximum number of frames assigned to each memory role, selection can leave slots unfilled.}
\label{tab:settings}
\centering
\small
\setlength{\tabcolsep}{4pt}
\begin{tabular}{@{}p{0.168\textwidth}p{0.38\textwidth}p{0.17\textwidth}p{0.17\textwidth}@{}}
\toprule
Symbol & Meaning & Oasis & DFoT \\
\midrule
\multicolumn{4}{l}{\emph{Diffusion schedule}} \\
$T$ & discrete noise levels & 1000 & 1000 \\
$t_s$ & stabilization level for context and clean memory & 14 & 0 \\
$t_{\mathrm{route}}$ & boundary between denoising stages & $T/2$ & $T/2$ \\
\addlinespace
\multicolumn{4}{l}{\emph{Memory capacity and routing}} \\
$L_{\mathrm{loc}}$ & local context frames & 8 & 8 \\
$M_{\mathrm{anc}},M_{\mathrm{cv}},M_{\mathrm{rev}}$ & anchor, complementary, revisit budgets & 2, 4, 2 & 1, 2, 1 \\
$W_{\mathrm{anc}}$ & training anchor window & 100 frames & 100 frames \\
\addlinespace
\multicolumn{4}{l}{\emph{Frustum coverage}} \\
$R_{\max}$ & frustum truncation radius & $30\,\mathrm{m}$ & $4S$ \\
$N_{\mathrm{pts}}$ & query-frustum probes & 4096 & 256 \\
$\tau_{\mathrm{rev}}$ & minimum revisit overlap & 0.6 & 0.6 \\
$\Omega_r^{\mathrm{co}},\Omega_r^{\mathrm{fi}}$ & coarse / fine overlap probe grids & $4{\times}6{\times}2$ / $8{\times}14{\times}8$ & $4{\times}6{\times}2$ / $8{\times}14{\times}8$ \\
\addlinespace
\multicolumn{4}{l}{\emph{Candidate selection and pose diversity}} \\
$N_{\mathrm{pre}}$ & pose-preselected candidates & 32 & -- \\
$\tau_{\mathrm{cv}}$ & minimum shared area & 0.3 & 0.3 \\
$\delta_{\mathrm{cv}}$ & minimum pose novelty & 0.1 & 0.1 \\
$s_p$ & translation scale in $d_{\mathrm{pose}}$ & $30\,\mathrm{m}$ & $S$ \\
\midrule
\multicolumn{4}{l}{\emph{Training-time regularization}} \\
$p_{\mathrm{sel}}$ & selection-dropout probability & 0.1 & 0 \\
$p_{\operatorname{stab}}$ & stabilized-memory branch probability & 0.25 & 0.25 \\
$\gamma_{\mathrm{snr}}$ & inherited loss-weight decay in $w(t_i)$ & 0.96 & -- \\
$\mathrm{SNR}_{\max}$ & inherited SNR clip in $w(t_i)$ & 5 & -- \\
\addlinespace
\multicolumn{4}{l}{\emph{Sampler and architecture}} \\
$N_{\mathrm{DDIM}},\eta$ & DDIM sampling steps, stochasticity & 20, 0 & 50, 0 \\
$P$ & patches per frame & 144 & 1024 / 256 \\
$D$ & backbone hidden width & 1024 & 128 / 256 / 576 / 1152 \\
$N_h$ & attention heads & 16 & 9 \\
\multicolumn{4}{l}{\emph{Trainable parameters}} \\
- & W$^4$Mem & 910.6M & 554.4M \\
- & WorldMem & 945.2M & 587.1M \\
\bottomrule
\end{tabular}
\end{table}

\section{Role-Factorized Memory Selection}
\label{app:selection}

This appendix provides the full algorithmic details of the three memory selectors introduced in Section~\ref{sec:roles}. All retrieval is causal. For a target pack beginning at index $n$, the distant candidate pool is $\mathcal D_n=\{j:0\le j<n-L_{\mathrm{loc}}\}$. Each role has a maximum capacity $M_s$, with $\sum_s M_s\le M$.

\paragraph{Pose distances.}
Write camera pose $p_i$ in terms of its translation $\mathbf c_i$, yaw--pitch coordinates $\boldsymbol\phi_i$, and unit forward direction $\mathbf f_i$. Anchor selection uses
\begin{equation}
d_{\mathrm{anc}}(i,j)
=\sqrt{\|\mathbf{c}_i-\mathbf{c}_j\|_2^2+
\|{\operatorname{wrap}(\boldsymbol\phi_i-\boldsymbol\phi_j)}\|_2^2},
\label{eq:anchor_distance}
\end{equation}
where $\operatorname{wrap}$ returns the shortest signed angular difference in the stored angle units. This distance combines the raw translation and yaw--pitch coordinates without rescaling. Complementary-view selection and revisit preselection instead use the dimensionless distance
\begin{equation}
d_{\mathrm{pose}}(i,j)
=\frac{\|\mathbf{c}_i-\mathbf{c}_j\|_2}{s_p}
+\frac{\arccos(\operatorname{clip}(\mathbf{f}_i^\top\mathbf{f}_j,-1,1))}{\pi},
\label{eq:pose_distance}
\end{equation}
where $s_p$ normalizes translation and clip restricts the inverse-cosine argument to $[-1, 1]$. On Minecraft, $s_p = R_{\max} = 30\,\mathrm{m}$. RealEstate10K poses have no metric scale, so we set $s_p = S$ and $R_{\max} = 4S$, where $S$ is the maximum camera-center distance between valid candidate frames and the active reference views in the current retrieval call, with $S = 1$ when this maximum is below $10^{-6}$.

\paragraph{Frustum overlap and union coverage.}
We estimate the overlap between two camera frusta using fixed 3D samples. For a reference camera $r$, let $\Omega_r^g$ be a deterministic set of points inside its frustum, truncated at $R_{\max}$, and let $\chi_j(\mathbf x)\in\{0,1\}$ indicate whether $\mathbf x$ also lies inside the truncated frustum of candidate camera $j$. The superscript $g\in\{\mathrm{rev},\mathrm{co},\mathrm{fi}\}$ denotes the sampling pattern used for revisit selection and the coarse and fine complementary-view passes. In particular, $|\Omega_q^{\mathrm{rev}}|=N_{\mathrm{pts}}$. We define the directed overlap as
\begin{equation}
\operatorname{ov}_{g}(j\mid r)
=\frac{1}{|\Omega_r^g|}
\sum_{\mathbf x\in\Omega_r^g}\chi_j(\mathbf x).
\label{eq:overlap}
\end{equation}
Because the samples are defined in the reference frustum, $\operatorname{ov}_{g}(j\mid r)$ need not equal $\operatorname{ov}_{g}(r\mid j)$. The score captures geometric overlap and does not model occlusion.

For revisit selection, we measure how much of the query frustum is covered by a set of candidate cameras:
\begin{equation}
\operatorname{cov}(S\mid q)
=\frac{1}{|\Omega_q^{\mathrm{rev}}|}
\sum_{\mathbf x\in\Omega_q^{\mathrm{rev}}}
\mathbf{1}\!\left[\max_{j\in S}\chi_j(\mathbf x)=1\right],
\label{eq:shared_overlap}
\end{equation}
where $\operatorname{cov}(\varnothing\mid q)=0$. Each query sample is counted once, even when it is covered by multiple cameras, so repeatedly covering the same region gives no additional gain.

\paragraph{Anchor selection.}
During training, anchors are selected from the $W_{\mathrm{anc}}$ observations immediately preceding the target pack:
\[
\mathcal A_n=\{j:\max(0,n-W_{\mathrm{anc}})\le j<n\}.
\]
At inference, the anchor pool is the full observed prefix with 600 frames on Minecraft and 100 frames on RealEstate10K. We initialize the set with the oldest available observation, $S_1^{\mathrm{anc}}=\{\min\mathcal A_n\}$, and apply farthest-point sampling:
\begin{equation}
\begin{aligned}
j_k^{\mathrm{anc}}
&=\operatorname*{arg\,max}_{j\in\mathcal A_n\setminus S_{k-1}^{\mathrm{anc}}}
\min_{\ell\in S_{k-1}^{\mathrm{anc}}}d_{\mathrm{anc}}(j,\ell),\\
S_k^{\mathrm{anc}}
&=S_{k-1}^{\mathrm{anc}}\cup\{j_k^{\mathrm{anc}}\}.
\end{aligned}
\label{eq:anchor_fps}
\end{equation}
At inference, anchors are selected once and kept fixed throughout the rollout. During training, they are reselected for every target pack, with $W_{\mathrm{anc}}=100$.

\paragraph{Revisit selection.}
The query is the final target frame $q=\max\mathcal{T}$ during training and the frame currently being generated at inference. From the distant pool $\mathcal{D}_n$, we first select up to $N_{\mathrm{pre}}$ candidates nearest to the query under the pose distance in Eq.~\eqref{eq:pose_distance}. We discard candidates with $\operatorname{ov}_{\mathrm{rev}}(j\mid q )<\tau_{\mathrm{rev}}$ and denote the surviving set by $\mathcal{V}_n^{\mathrm{rev}}$. Starting from $S_0^{\mathrm{rev}}=\varnothing$, we greedily select
the remaining candidate with the largest increase in query-frustum union coverage:
\begin{equation}
\begin{aligned}
j_k^{\mathrm{rev}}
&=\operatorname*{arg\,max}_{j\in\mathcal V_n^{\mathrm{rev}}\setminus S_{k-1}^{\mathrm{rev}}}
\left[
\operatorname{cov}(S_{k-1}^{\mathrm{rev}}\cup\{j\}\mid q)
-\operatorname{cov}(S_{k-1}^{\mathrm{rev}}\mid q)
\right],\\
S_k^{\mathrm{rev}}
&=S_{k-1}^{\mathrm{rev}}\cup\{j_k^{\mathrm{rev}}\}.
\end{aligned}
\label{eq:revisit_coverage}
\end{equation}
Ties are broken by higher query overlap and then by recency. Selection ends after $M_{\mathrm{rev}}$ frames have been chosen or the candidate set is exhausted. We denote the final selected set by $S_{\star}^{\mathrm{rev}}$.

\paragraph{Complementary-view selection.}
Complementary views are selected relative to both the target views and the chosen revisits. The reference set is
$\mathcal B_n=\mathcal T\cup S_\star^{\mathrm{rev}}$
during training and
$\mathcal B_n=\{n\}\cup S_\star^{\mathrm{rev}}$
during inference. Selected revisits are removed from the distant candidate pool.

For each reference, the coarse pass keeps an equal number of candidates from two rankings, overlap alone and overlap weighted by pose diversity. We merge the resulting shortlists across all references. The fine pass then keeps candidates that overlap at least one reference:
\[
\max_{r\in\mathcal B_n}
\operatorname{ov}_{\mathrm{fi}}(j\mid r)
\ge \tau_{\mathrm{cv}},
\]
forming the filtered pool $\widetilde{\mathcal D}_n$. Starting from $S_0^{\mathrm{cv}}=\varnothing$, we select complementary views by
\begin{equation}
\begin{aligned}
j_k^{\mathrm{cv}}
&=\operatorname*{arg\,max}_{j\in\widetilde{\mathcal D}_n\setminus S_{k-1}^{\mathrm{cv}}}
\min_{\ell\in\mathcal B_n\cup S_{k-1}^{\mathrm{cv}}}
d_{\mathrm{pose}}(j,\ell),\\
S_k^{\mathrm{cv}}
&=S_{k-1}^{\mathrm{cv}}\cup\{j_k^{\mathrm{cv}}\}.
\end{aligned}
\label{eq:complementary_fps}
\end{equation}
The distance is measured against both the reference set and previously selected complementary views, so each new frame must add a distinct viewpoint beyond the evidence already available. Selection stops after $M_{\mathrm{cv}}$ frames or when the best remaining pose novelty falls below $\delta_{\mathrm{cv}}$. Ties are broken by higher fine overlap and then by recency.

Finally, the indices in $S_\star^{\mathrm{anc}}$, $S_\star^{\mathrm{rev}}$, and $S_\star^{\mathrm{cv}}$ are converted to records $(\hat z_j,p_j,j)$ and assigned to their corresponding memory streams.

\paragraph{Frustum membership.}
To evaluate $\chi_j(\mathbf x)$, we first transform point $\mathbf x$ into the coordinate system of camera $j$:
\[
\mathbf x^{\mathrm{cam}}
=\mathbf R_j^\top(\mathbf x-\mathbf c_j).
\]
For an image of size $W_{\mathrm{img}}\times H_{\mathrm{img}}$, focal lengths $(f_x,f_y)$, and a centered principal point, $\mathbf x$ lies inside the truncated frustum when
\begin{equation}
\begin{aligned}
x_z^{\mathrm{cam}}&>0,
&|x_x^{\mathrm{cam}}|
&\le x_z^{\mathrm{cam}}\frac{W_{\mathrm{img}}}{2f_x},\\
\|\mathbf x-\mathbf c_j\|_2&\le R_{\max},
&|x_y^{\mathrm{cam}}|
&\le x_z^{\mathrm{cam}}\frac{H_{\mathrm{img}}}{2f_y}.
\end{aligned}
\label{eq:frustum}
\end{equation}
These conditions place the point in front of the camera, within the image bounds, and no farther than $R_{\max}$. This is a geometric frustum test and does not account for occlusion.

\paragraph{Frustum sampling.}
Revisit overlap and union coverage using fixed samples inside the truncated query frustum, with $N_{\mathrm{pts}}=4096$ on Minecraft and $N_{\mathrm{pts}}=256$ on RealEstate10K.
The same samples are reused for every candidate compared with a given query. Complementary-view filtering uses deterministic grids over the two image-plane axes and depth, with $4\times6\times2$ for the coarse pass and $8\times14\times8$ for the fine pass. Keeping these samples fixed makes candidate--reference comparisons consistent without requiring scene rendering.

\paragraph{Training-time selection.}
With probability $p_{\mathrm{sel}}$, training replaces all structured selectors with sampling without replacement from their respective causal pools, retaining budgets and role labels. The reader must therefore use content and geometry rather than rely on role identity alone. Algorithms~\ref{alg:selection} and~\ref{alg:selection_train} summarize inference and training; selection dropout is used only during training.

\paragraph{Memory ablation settings.}
The memory-design ablations retain our unified reader and DMC.
In \textit{Anc.$\to$rev.}, the two anchor slots are filled with
revisit frames. In \textit{C.v.$\to$rev.}, the four complementary-view
slots are filled with revisit frames. Both tests retain eight
memory slots. The \textit{Revisit-only} variant selects eight frames using the
WorldMem-style selector without an overlap threshold. These frames
form one stream and remain active throughout denoising.
Target-relative geometry and DMC are retained, while role
embeddings and count correction are removed. This is an ablation
of W$^4$Mem, not the WorldMem baseline reported in Table~\ref{tab:minecraft_main}.

\paragraph{Selection with a fixed reader.}
The variants in Table~\ref{tab:memsel} change only the memory selection of the final model. Everything else stays the same, including the unified reader, role embeddings, count correction, routing, and DMC. In \textit{WorldMem sel.}, all eight memories are retrieved by the WorldMem selector. In \textit{Rev. in anc. slots} and \textit{Rev. in c.v. slots}, revisit frames fill the two anchor slots or the four complementary-view slots. Relative to WorldMem, the WorldMem sel. variant also lowers LPIPS from 0.407 to 0.340 while MSE stays nearly unchanged. Placing revisits in the anchor slots lowers PSNR by 1.9\,dB, and placing them in the complementary-view slots raises LPIPS from 0.262 to 0.271.

\begin{algorithm}[t]
\caption{Role-factorized memory selection at inference.}
\label{alg:selection}
\small
\begin{algorithmic}[1]
\Require Observed-prefix poses $\mathcal P^{\mathrm{obs}}$, history poses $\mathcal P_{<n}$, and query pose $p_n$
\If{$S_\star^{\mathrm{anc}}$ is not initialized}
    \State Select $M_{\mathrm{anc}}$ anchors from $\mathcal P^{\mathrm{obs}}$ by Eq.~\eqref{eq:anchor_fps}, seeded by the oldest frame
\EndIf
\State $\mathcal D_n\gets\{j:0\le j<n-L_{\mathrm{loc}}\}$
\State From the $N_{\mathrm{pre}}$ candidates in $\mathcal D_n$ nearest to $p_n$, keep those with $\operatorname{ov}_{\mathrm{rev}}(j\mid n)\ge\tau_{\mathrm{rev}}$
\State Select up to $M_{\mathrm{rev}}$ revisits $S_\star^{\mathrm{rev}}$ by Eq.~\eqref{eq:revisit_coverage}
\State $\mathcal B_n\gets\{n\}\cup S_\star^{\mathrm{rev}}$
\State Form $\widetilde{\mathcal D}_n$ from $\mathcal D_n\setminus S_\star^{\mathrm{rev}}$ using the coarse shortlist and fine-overlap threshold $\tau_{\mathrm{cv}}$
\State Select up to $M_{\mathrm{cv}}$ complementary views $S_\star^{\mathrm{cv}}$ by Eq.~\eqref{eq:complementary_fps}, stopping below $\delta_{\mathrm{cv}}$
\State \Return $\mathcal M_n=\mathcal M_n^{\mathrm{anc}}\uplus\mathcal M_n^{\mathrm{cv}}\uplus\mathcal M_n^{\mathrm{rev}}$
\end{algorithmic}
\end{algorithm}

\begin{algorithm}[t]
\caption{Role-factorized memory selection during training.}
\label{alg:selection_train}
\small
\begin{algorithmic}[1]
\Require Target set $\mathcal T$, where $n=\min\mathcal T$ and $q=\max\mathcal T$; history poses $\mathcal P_{<n}$
\State $\mathcal A_n\gets\{j:\max(0,n-W_{\mathrm{anc}})\le j<n\}$
\State $\mathcal D_n\gets\{j:0\le j<n-L_{\mathrm{loc}}\}$
\If{$\operatorname{Bernoulli}(p_{\mathrm{sel}})=1$}
    \State Randomly sample $S_\star^{\mathrm{anc}}\subset\mathcal A_n$ and disjoint $S_\star^{\mathrm{rev}},S_\star^{\mathrm{cv}}\subset\mathcal D_n$ at their respective budgets
    \State \Return the corresponding role-tagged memory streams
\EndIf
\State Select $M_{\mathrm{anc}}$ anchors $S_\star^{\mathrm{anc}}$ by Eq.~\eqref{eq:anchor_fps}, seeded by $\min\mathcal A_n$
\State From the $N_{\mathrm{pre}}$ candidates in $\mathcal D_n$ nearest to $p_q$, keep those with $\operatorname{ov}_{\mathrm{rev}}(j\mid q)\ge\tau_{\mathrm{rev}}$
\State Select up to $M_{\mathrm{rev}}$ revisits $S_\star^{\mathrm{rev}}$ by Eq.~\eqref{eq:revisit_coverage}
\State $\mathcal B_n\gets\mathcal T\cup S_\star^{\mathrm{rev}}$
\State Form $\widetilde{\mathcal D}_n$ from $\mathcal D_n\setminus S_\star^{\mathrm{rev}}$ using the coarse shortlist and fine-overlap threshold $\tau_{\mathrm{cv}}$
\State Select up to $M_{\mathrm{cv}}$ complementary views $S_\star^{\mathrm{cv}}$ by Eq.~\eqref{eq:complementary_fps}, stopping below $\delta_{\mathrm{cv}}$
\State \Return $\mathcal M_n=\mathcal M_n^{\mathrm{anc}}\uplus\mathcal M_n^{\mathrm{cv}}\uplus\mathcal M_n^{\mathrm{rev}}$
\end{algorithmic}
\end{algorithm}

\section{Diffusion Objective and Memory Corruption}
\label{app:objective}

\paragraph{Target-only objective.}
Training uses the velocity objective in Eq.~\eqref{eq:velocity_loss}. We retain the backbone's cumulative-SNR weighting, with decay $\gamma_{\mathrm{snr}}=0.96$ and clipping threshold $\mathrm{SNR}_{\max}=5$. Because the weight accumulates along the causal frame chain, it depends on preceding noise levels as well as the current target timestep. Memory frames provide conditioning only, they receive no direct denoising loss, and the memory pathway is trained through its contribution to target predictions.

\paragraph{Query-conditioned corruption interval.}
For the inherited $T=1000$-level diffusion process, the signal coefficient and log-SNR are
\begin{equation}
\bar\alpha_t=\prod_{s\le t}(1-\beta_s),
\qquad
\lambda(t)=\log\bar\alpha_t-\log(1-\bar\alpha_t),
\label{eq:logsnr}
\end{equation}
where $\beta_s$ is the backbone's variance schedule. Larger timesteps correspond to lower log-SNR and noisier latents. The endpoints used by DMC are
\begin{equation}
\lambda_q=\max_{i\in\mathcal T}\lambda(t_i),
\qquad
\lambda_s=\lambda(t_s),
\label{eq:dmc_endpoints}
\end{equation}
where $\lambda_q$ is the log-SNR of the cleanest target in the pack and $\lambda_s$ corresponds to the stabilization timestep used at inference.
Given the target timesteps, each active memory frame $j$ independently
samples a log-SNR level:
\begin{equation}
\widetilde\lambda_j
\sim \mathcal U\!\left[
\lambda_q,\max(\lambda_q,\lambda_s)
\right].
\label{eq:dmc_lambda}
\end{equation}
When $\lambda_q\ge\lambda_s$, the interval collapses and
$\widetilde\lambda_j=\lambda_q$. Otherwise, sampling is uniform in
log-SNR between the cleanest target and the stabilization level.
We map the sampled log-SNR to the nearest discrete timestep:
\begin{equation}
\widetilde t_j
=
\operatorname*{arg\,min}_{t\in\{0,\dots,T-1\}}
\bigl|\lambda(t)-\widetilde\lambda_j\bigr|.
\label{eq:dmc_round}
\end{equation}
In the diffused branch, $\widetilde t_j$ never exceeds the minimum
target timestep.

\paragraph{Memory presentation.}
Let $\hat z_j$ denote the stored latent of memory frame $j$.
During training, every $\hat z_j$ comes from a ground-truth frame.
We apply the same forward diffusion process used for target latents:
\begin{equation}
\widetilde z_j
=
\sqrt{\bar\alpha_{\widetilde t_j}}\,\hat z_j
+
\sqrt{1-\bar\alpha_{\widetilde t_j}}\,\epsilon_j,
\qquad
\epsilon_j\sim\mathcal N(\mathbf 0,\mathbf I).
\label{eq:dmc_forward}
\end{equation}
This varies memory fidelity during training without reproducing all
errors that occur in generated frames. Each active memory then uses
either the stabilized or the diffused branch:
\begin{equation}
(z_j^{\mathrm{in}},t_j^{\mathrm{in}})
=
\begin{cases}
\left(\sqrt{\bar\alpha_{t_s}}\,\hat z_j,\;t_s\right),
& \xi_j=1,\\[2pt]
(\widetilde z_j,\;\widetilde t_j),
& \xi_j=0,
\end{cases}
\qquad
\xi_j\sim\operatorname{Bernoulli}(p_{\mathrm{stab}}).
\label{eq:dmc_branch}
\end{equation}

The branch variable and corruption level are sampled independently per slot, allowing a pack to contain memories of different fidelities.
Each memory frame receives the sampled timestep for a noisy slot and the dataset-specific stabilization timestep $t_s$ for a stabilized slot.
These operations apply only to roles activated by Eq.~\eqref{eq:routing}; the routing stage is determined by the query, not by the sampled memory corruption.

\paragraph{Stabilization at training and inference.}
The stabilized branch uses $\operatorname{stab}(z)=\sqrt{\bar{\alpha}_{t_s}}z$ without random noise, with $t_s=14$ on Minecraft and $t_s=0$ on RealEstate10K.
It therefore differs from a forward-diffusion sample at the same timestep. At inference, this deterministic scaling is applied to completed context frames and all active memory frames. During training, the branch is selected with probability $p_{\operatorname{stab}}=0.25$, directly exposing the reader to the inference-time input transformation. Stabilization controls how a latent is presented; it does not make an imperfect generated frame equivalent to a ground-truth observation.

\paragraph{Corruption ablation settings.}
We use a zero-indexed 1000-step schedule with $t_s=14$ (configured level 15). \textit{Uniform sample} independently draws $t_m$ uniformly from ${14,\ldots,t_q}$, setting $t_m=t_q$ when $t_q\leq14$. Here, $t_q$ is the minimum valid target timestep.
\textit{Shuffled query} takes the query log-SNR bound $\lambda_d$ from the next example in cyclic per-GPU batch order within the same noise stratum (mean target timestep $\geq500$ or $<500$), leaving singletons unchanged. Only the bound is reassigned, it samples log-SNR uniformly from $[\lambda_d,\max{\lambda_d,\lambda(14)}]$ and maps it to the nearest timestep.
These variants retain the stabilized branch independently per slot with probability 0.25 $\sqrt{\bar{\alpha}_{14}}z_m$, without additive noise and with timestep 14.
\textit{Without DMC} and all variants at evaluation use only stabilized memory.

\paragraph{Structured memory corruption.}
Table~\ref{tab:struct_corrupt} in Section~\ref{sec:ablations} reports the structured corruption variants. Gaussian forward diffusion varies memory fidelity but does not reproduce the structured errors of generated frames. We therefore also train with structured latent corruptions of the memory: blur, photometric drift, affine misalignment, and stale-content patches that overwrite local regions with outdated content. As in DMC, the severity of each corruption is tied to the query noise level, so memories paired with noisier targets receive stronger perturbations, and the 25\% of memory slots in the stabilized branch stay clean. Both variants use the same recipe as the final model. Structured only replaces the Gaussian corruption with the structured one, and W$^4$Mem + structured applies both corruptions to each diffused memory slot. Compared with Gaussian DMC alone, the combination also lowers MSE from 0.03063 to 0.02950, while PSNR stays almost unchanged.

\section{Architecture and Optimization Details}
\label{app:architecture}

\paragraph{Minecraft Backbone and model structure.}
The DiT backbone uses width $D=1024$, depth 16, $N_h=16$ heads, and $P=144$ patches on a $9\times16$ grid. Each block applies spatial, causal temporal, and target-to-memory attention. The memory branch has separate normalization parameters and a post-attention MLP. Targets attend causally to earlier targets; memory frames attend only to themselves with zero action conditions. The reader alone transfers memory information to targets and returns zero when no memory is active.

\paragraph{RealEstate10K backbone and memory reader.}
We use DFoT with the configuration listed in Table~\ref{tab:settings}.
The memory reader is inserted after each of 32 Transformer blocks, six encoder blocks at $32\times32$ resolution, twenty bottleneck blocks at
$16\times16$, and six decoder blocks at $32\times32$. Memory frames follow the same U-ViT hierarchy as the local frames, giving hidden widths of 576 and 1152 at the two insertion resolutions. Relative Plücker and role features are projected to the corresponding layer width. Each insertion point has separate Q/K/V/O, FFN, AdaLN, and output-gate parameters, while the camera-and-role conditioning module is shared across blocks with width-specific projection heads.

\paragraph{Target-relative camera geometry.}
For camera-to-world transforms $\mathbf C_i,\mathbf C_j$, the transform from memory camera $j$ to target camera $i$ is
\begin{equation}
\mathbf C_{i\leftarrow j}=\mathbf C_i^{-1}\mathbf C_j
=\begin{bmatrix}\mathbf R_{i\leftarrow j} & \mathbf c_{i\leftarrow j}\\[2pt]
\mathbf 0^\top & 1\end{bmatrix},
\label{eq:relative_transform}
\end{equation}
The translation and rotation are expressed in the target frame. For a token at pixel offset $(u_\ell,v_\ell)$ from the principal point, the camera ray, target-relative direction and moment, and Pl\"ucker features are
\begin{align}
\mathbf d^{\mathrm{cam}}_\ell
&=\operatorname{normalize}\!\left((u_\ell/f_x,\,v_\ell/f_y,\,1)^\top\right),
\label{eq:token_ray}\\
\mathbf d_{ij\ell}&=\operatorname{normalize}(\mathbf R_{i\leftarrow j}\mathbf d^{\mathrm{cam}}_\ell),
\qquad \mathbf m_{ij\ell}=\mathbf c_{i\leftarrow j}\times\mathbf d_{ij\ell},
\label{eq:plucker_parts}\\
\mathbf g_{ij\ell}&=[\,\mathbf m_{ij\ell};\,\mathbf d_{ij\ell}\,]\in\mathbb R^6,
\qquad \mathbf G_{ij}=[\,\mathbf g_{ij1};\ldots;\mathbf g_{ijP}\,]\in\mathbb R^{P\times6}.
\label{eq:plucker_full}
\end{align}
Camera-frame rays can be precomputed for a fixed camera model and token grid. All roles share these target-dependent features, which are invariant to a common rigid transformation of the trajectory.

\paragraph{Unified Memory Reader.}
In the unified memory reader attention, queries use target visual features, keys add role embedding and target-relative geometry to memory features, and values contain timestep-conditioned visual features, without explicit role, geometry:
\begin{align}
\mathbf q_{iu}&=\mathbf W_Q\mathbf h^{\mathrm q}_{iu},
\label{eq:reader_query}\\
\mathbf k_{ij\ell}&=\mathbf W_K\bigl(\mathbf h^{\mathrm m}_{j\ell}+\mathbf e_{\rho(j)}+\mathbf W_g\mathbf g_{ij\ell}\bigr),
\label{eq:reader_key}\\
\mathbf v_{j\ell}&=\mathbf W_V\mathbf h^{\mathrm m}_{j\ell}.
\label{eq:reader_value}
\end{align}
Role and geometry guide attention without entering the values directly. The attention logits are
\begin{equation}
L_{iu,j\ell}=\frac{\mathbf q_{iu}^\top\mathbf k_{ij\ell}}{\sqrt{d_h}}
+b_{\rho(j)}+\mu_j,
\qquad
b_s=-\log\bigl(\max(n_s,1)\bigr),
\label{eq:reader_logit}
\end{equation}
where $\mu_j=-\infty$ masks an unfilled slot and $n_s$ counts active frames of role $s$. To make the count correction explicit, let $\mathcal S_+=\{s\in\mathcal S:n_s>0\}$ and $E_{ij\ell}=\exp(\mathbf q_{iu}^\top\mathbf k_{ij\ell}/\sqrt{d_h})$ for filled slots. When at least one memory frame is active,
\begin{equation}
\sum_{j,\ell}\operatorname{softmax}_{(j,\ell)}\!\bigl(L_{iu,j\ell}\bigr)\,\mathbf v_{j\ell}
=\frac{\sum_{s\in\mathcal S_+}n_s^{-1}\sum_{j\in s}\sum_\ell E_{ij\ell}\,\mathbf v_{j\ell}}
{\sum_{s\in\mathcal S_+}n_s^{-1}\sum_{j\in s}\sum_\ell E_{ij\ell}}.
\label{eq:reader_normalized}
\end{equation}
Dividing by the active frame count offsets stream cardinality without imposing equal role weights; attention still depends on learned query--key similarities.

\paragraph{Reader implementation.}
The zero-initialized role table $\mathbf e\in\mathbb R^{4\times D}$ has one row for targets and one for each memory role. Head outputs are concatenated, passed through the memory branch's MLP, and gated into target residuals. A zero dummy key/value pair avoids an undefined softmax for fully masked packs; its update is gated to zero.

\paragraph{Nominal routing cost.}
Let $c^{(\kappa)}$ be the stage indicator in Eq.~\eqref{eq:routing} at DDIM step $\kappa$, and let $\pi_{\mathrm H}=N_{\mathrm{DDIM}}^{-1}\allowbreak\sum_{\kappa=1}^{N_{\mathrm{DDIM}}}c^{(\kappa)}$ denote the fraction of high-noise steps. When all selected slots are filled, the mean number of memory frames read per step and the reduction relative to reading all roles are
\begin{equation}
\begin{aligned}
\overline M
&=\pi_{\mathrm H}(M_{\mathrm{anc}}+M_{\mathrm{rev}})
+(1-\pi_{\mathrm H})(M_{\mathrm{cv}}+M_{\mathrm{rev}}),\\
\rho_{\mathrm{KV}}
&=1-\frac{\overline M}{M_{\mathrm{anc}}+M_{\mathrm{cv}}+M_{\mathrm{rev}}},
\end{aligned}
\label{eq:budget}
\end{equation}
where $\overline M$ counts active memory frames and $\rho_{\mathrm{KV}}$ denotes the corresponding reduction in the memory key/value budget. With $\pi_{\mathrm H}=1/2$, routing reads four frames at high noise and six at low noise, giving $\overline M=5$ rather than eight. The resulting 37.5\% reduction concerns memory tokens, not total model computation or history storage. Actual occupancy can be lower when too few revisit candidates pass the overlap threshold or complementary-view selection stops early.

Relative to WorldMem, W$^4$Mem reduces peak GPU memory by 36.9\% and inference time by 23.5\%. This end-to-end measurement includes the local stream and backbone computation, which are not removed by memory routing.

\paragraph{Computation cost breakdown.}
Table~\ref{tab:cost} in Section~\ref{sec:ablations} splits the per-frame inference time on Minecraft. Both methods use the same Oasis DiT backbone with about 0.9B parameters at $360\times640$ resolution, 20 DDIM steps, and frame-by-frame sliding-window generation, so the backbone pass with its eight-frame local window takes 0.942\,s per frame for both. Peak GPU memory is 6.18\,GB for W$^4$Mem and 9.79\,GB for WorldMem, and trainable parameters are listed in Table~\ref{tab:settings}.

\paragraph{Optimization.}
We train with AdamW, $\beta=(0.9,0.99)$, weight decay $2\times10^{-3}$, and 500 warmup steps. Memory modules are trained from step zero at learning rate $8\times10^{-5}$. The DiT is unfrozen at step 10k and trained at $2\times10^{-5}$. Training runs for 200k steps with global batch size 128 on eight H200 GPUs.

\paragraph{Comparison of Memory Designs}
Table~\ref{tab:memory_comparison} compares recent memory-based video world models in terms of memory representation, retrieval, geometry, memory fidelity, and reading strategy. Most existing methods mainly differ in how memory is stored and retrieved, while W$^4$Mem additionally conditions memory fidelity on the query denoising state and changes memory usage across denoising stages. Here, $\checkmark$ indicates an explicit design, $\triangle$ indicates a related but non-equivalent mechanism, and -- indicates that no corresponding mechanism is explicitly described.

\begin{figure}[ht]
    \centering
    \includegraphics[width=0.60\linewidth]{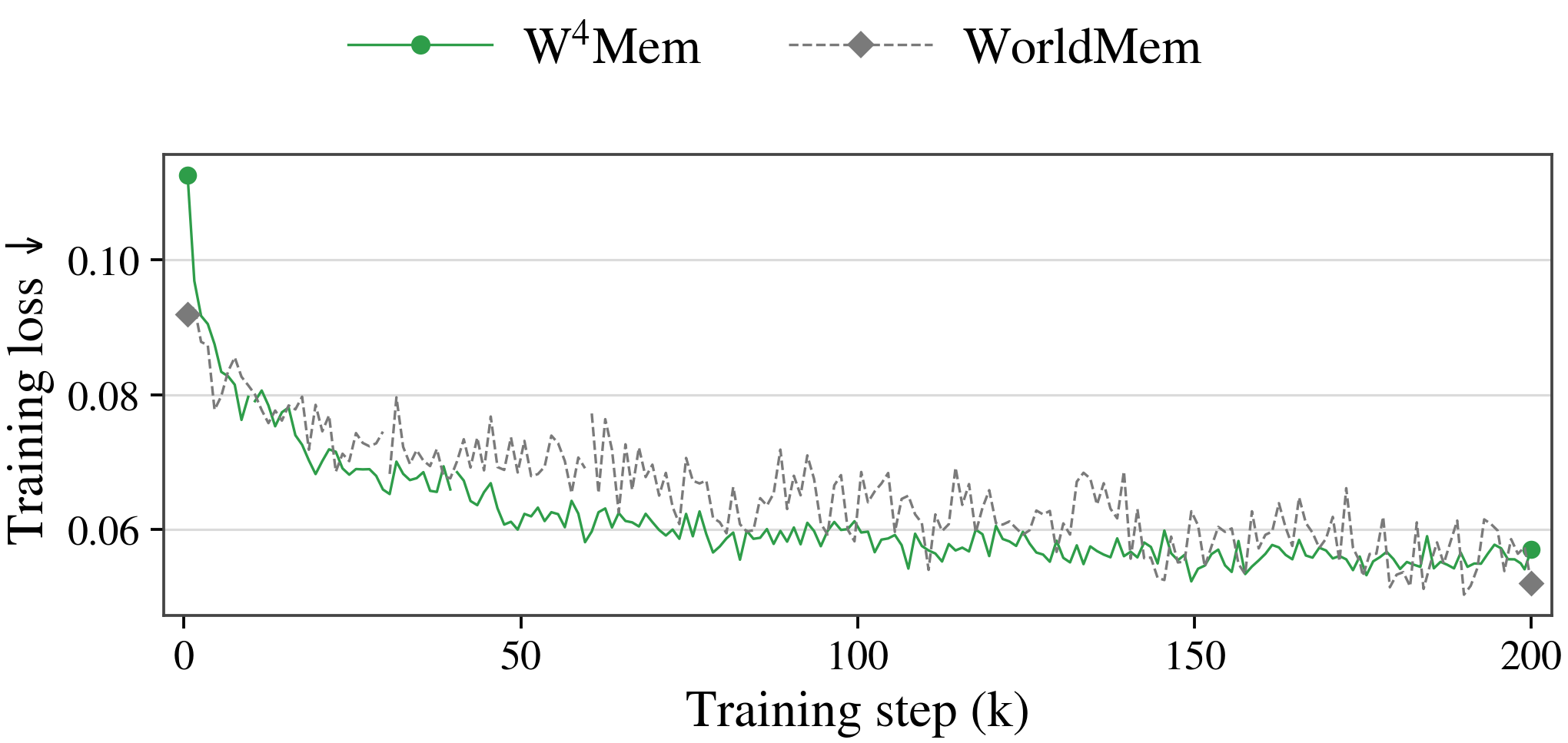}
    \caption{\textbf{Training loss curve on Minecraft.} W$^4$Mem and WorldMem trained with the same 200k-step recipe.}
    \label{fig:train_loss}
\end{figure}

\begin{figure}[ht]
    \centering
    \includegraphics[width=\linewidth]{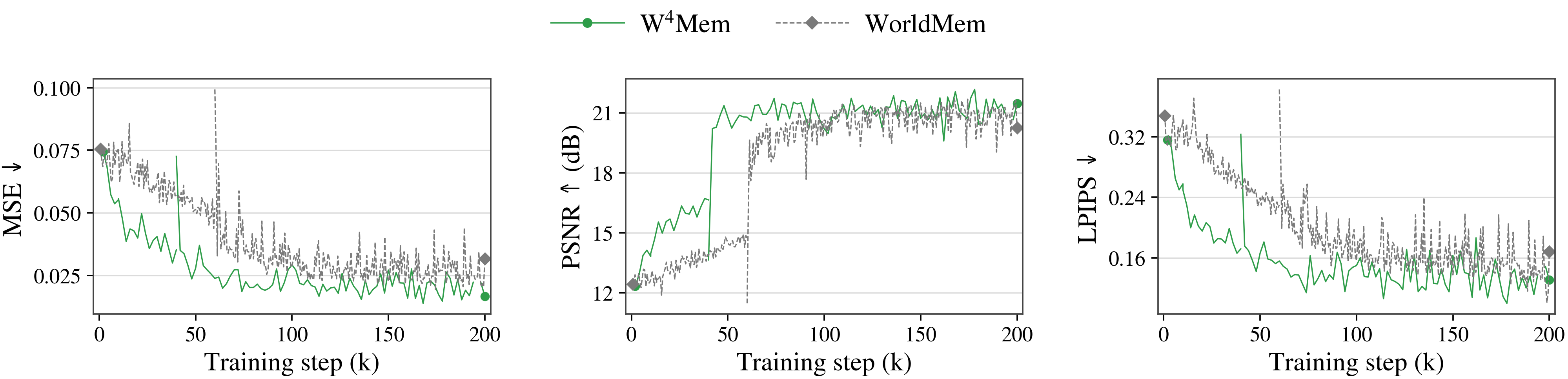}
    \caption{\textbf{Validation metrics during training on Minecraft.} MSE, PSNR, and LPIPS of W$^4$Mem and WorldMem under the same recipe and evaluation protocol.}
    \label{fig:train_eval}
\end{figure}

\Needspace{10\baselineskip}
\paragraph{Training convergence.}
Figures~\ref{fig:train_loss} and~\ref{fig:train_eval} compare W$^4$Mem and WorldMem on Minecraft under the same training recipe above, with the same backbone initialization, 200k steps, global batch size 128, and optimizer settings. Figure~\ref{fig:train_loss} shows the training loss, and Figure~\ref{fig:train_eval} reports MSE, PSNR, and LPIPS on validation set, measured every 5k steps.
To save training time, we set these validation rollouts to 100 frames, so their values differ from Table~\ref{tab:minecraft_main}.
As shown in Figures~\ref{fig:train_loss}, W$^4$Mem's loss is stable and lower than WorldMem. Both training losses flatten over the last 50k steps, and the validation metrics of WorldMem change little after about 150k steps, so the WorldMem baseline has converged. W$^4$Mem converges faster. It reaches a PSNR of about 21\,dB at around 50k steps, while WorldMem needs about 100k steps to reach 20.5\,dB, and its MSE and LPIPS stay stable and below those of WorldMem for most of training and at the final checkpoint.

\begin{table}[H]
    \centering
\caption{\textbf{Comparison of memory designs for long-horizon video world models.} $\checkmark$ denotes an explicit design, $\triangle$ denotes a related but non-equivalent mechanism, and -- denotes that no corresponding mechanism is explicitly described.}
    \label{tab:memory_comparison}
    \small
    \setlength{\tabcolsep}{4pt}
    \renewcommand{\arraystretch}{1.12}

    \begin{tabularx}{\textwidth}{
        >{\raggedright\arraybackslash}p{2.35cm}
        >{\raggedright\arraybackslash}p{3.10cm}
        >{\raggedright\arraybackslash}X
        >{\centering\arraybackslash}p{1.35cm}
        >{\centering\arraybackslash}p{1.70cm}
        >{\centering\arraybackslash}p{1.70cm}
    }
        \toprule
        \textbf{Method} &
        \textbf{Memory representation} &
        \textbf{Retrieval} &
        \textbf{Geometry} &
        \makecell{\textbf{Noise-aware}\\\textbf{training}} &
        \makecell{\textbf{Stage-aware}\\\textbf{reading}} \\
        \midrule

        WorldMem & Frames + states & View overlap + recency & \checkmark & -- & -- \\
        Context-as-Memory & Frames & FOV overlap & \checkmark & -- & -- \\
        Long-term Spatial Memory & 3D spatial + episodic memory & Geometry-grounded & \checkmark & -- & -- \\
        VMem & Surfel-indexed views & Visible top-$K$ views & \checkmark & -- & -- \\
        DecMem & Global + local latent memory & Sparse blocks & \checkmark & -- & -- \\
        MemLearner & Context memory & Learned query & $\triangle$ & -- & -- \\
        AlayaWorld & Sink + compressed history + depth-warped spatial memory & Max-coverage via depth warping & \checkmark & $\triangle$ & -- \\
        GIM-World & Implicit memory tokens & Geometry-aware compression & \checkmark & -- & -- \\
        \midrule
        \rowcolor{oursrow}\textbf{W$^4$Mem (Ours)} & \textbf{Role-factorized frames} & \textbf{Role + geometry} & \checkmark & \checkmark & \checkmark \\
        \bottomrule
    \end{tabularx}
\end{table}

\clearpage
\section{Additional Quantitative Results}
\label{app:quantitative}

This appendix provides additional quantitative results referenced in Section~\ref{sec:experiments}, including the first and final Minecraft bins, ablation results across the rollout, and the final RealEstate10K return bin.

\paragraph{Minecraft bin endpoints.}
Table~\ref{tab:minecraft_bins} compares the first and final 100-frame bins for WorldMem and W$^4$Mem. Their MSE values are similar in the first bin, but the gap widens as the rollout progresses. W$^4$Mem also achieves lower per-bin FID at both endpoints and shows substantially less degradation between them. These results complement the full rollout curves in Figure~\ref{fig:minecraft_horizon}.

\begin{table}[H]
\caption{\textbf{Minecraft first- and final-bin results.} Each bin contains 100 generated frames; growth is the ratio of bin 5 to bin 1. FID is computed separately for each bin, not pooled across the rollout. Lower values are better; the best values are bolded.}
\label{tab:minecraft_bins}
\centering
\small
\setlength{\tabcolsep}{5pt}
\begin{tabular}{lcccccc}
\toprule
\multirow{2}{*}{Method} & \multicolumn{3}{c}{MSE $\downarrow$} & \multicolumn{3}{c}{per-bin FID $\downarrow$} \\
\cmidrule(lr){2-4}\cmidrule(lr){5-7}
& bin 1 & bin 5 & growth & bin 1 & bin 5 & growth \\
\midrule
WorldMem & 0.02038 & 0.06696 & $3.3\times$ & 8.10 & 107.40 & $13.3\times$ \\
\rowcolor{oursrow}\textbf{W$^4$Mem (Ours)} & \textbf{0.01906} & \textbf{0.03593} & $\mathbf{1.9\times}$ & \textbf{5.87} & \textbf{16.27} & $\mathbf{2.8\times}$ \\
\bottomrule
\end{tabular}
\end{table}

\paragraph{Pooled versus per-bin distributional metrics.}
The FID in Table~\ref{tab:minecraft_main} is computed from all 150{,}000 generated frames, while Table~\ref{tab:minecraft_bins} and Figure~\ref{fig:minecraft_horizon} evaluate each 100-frame bin against its corresponding reference population. Pooled FID is not the average of the bin-wise scores. The pooled statistic summarizes the complete rollout; the bin-wise scores reveal how distributional quality changes with generation horizon. The same distinction applies to pooled and per-bin FID on RealEstate10K.

\paragraph{RealEstate10K final return bin.}
Table~\ref{tab:re10k_final_bin} reports the final 25-frame bin, $[275,300)$, in Figure~\ref{fig:re10k_horizon}. W$^4$Mem reduces MSE by 25.1\% relative to WorldMem in this bin, close to the 24.8\% reduction over the complete loop. It also improves PSNR, LPIPS, and FID, while its SSIM is lower than WorldMem's.

\begin{table}[H]
\caption{\textbf{RealEstate10K quality in the final 25-frame bin.} Best values are bolded.}
\label{tab:re10k_final_bin}
\centering
\small
\setlength{\tabcolsep}{5pt}
\begin{tabular}{lccccc}
\toprule
Method & MSE $\downarrow$ & PSNR $\uparrow$ & LPIPS $\downarrow$ & SSIM $\uparrow$ & FID $\downarrow$ \\
\midrule
DFoT & 0.1717 & 7.80 & 0.8587 & 0.1757 & 278.0 \\
WorldMem & 0.1470 & 8.85 & 0.8756 & \textbf{0.2604} & 217.0 \\
\rowcolor{oursrow}\textbf{W$^4$Mem (Ours)} & \textbf{0.1101} & \textbf{9.90} & \textbf{0.7000} & 0.2423 & \textbf{194.0} \\
\bottomrule
\end{tabular}
\end{table}

\paragraph{Results across evaluation seeds.}
Table~\ref{tab:minecraft_seed_results} reports the individual results for evaluation seeds 42 and 43. W$^4$Mem outperforms WorldMem on all four metrics under both seeds. The variation between seeds is small relative to the performance gap. W$^4$Mem achieves FID values of 8.91 and 9.14, compared with 50.48 and 50.03 for WorldMem.

\begin{table}[htbp]
    \centering
\caption{\textbf{Minecraft results across evaluation seeds.}}
    \label{tab:minecraft_seed_results}
    \small
    \setlength{\tabcolsep}{8pt}
    \renewcommand{\arraystretch}{1.1}
    \begin{tabular}{@{}lccccc@{}}
        \toprule
        Method & Seed & MSE $\downarrow$ & PSNR $\uparrow$
        & LPIPS $\downarrow$ & FID $\downarrow$ \\
        \midrule
        WorldMem & 42 & 0.04905 & 18.896 & 0.4098 & 50.48 \\
        WorldMem & 43 & 0.04681 & 19.049 & 0.4049 & 50.03 \\
        \midrule
        \rowcolor{oursrow}\textbf{W$^4$Mem (Ours)} & 42
        & 0.03017 & 22.691
        & 0.2607 & 8.91 \\
        \rowcolor{oursrow}\textbf{W$^4$Mem (Ours)} & 43
        & 0.03109 & 22.612
        & 0.2640 & 9.14 \\
        \bottomrule
    \end{tabular}
\end{table}

\begin{figure}[ht]
    \centering
    \includegraphics[width=\linewidth]{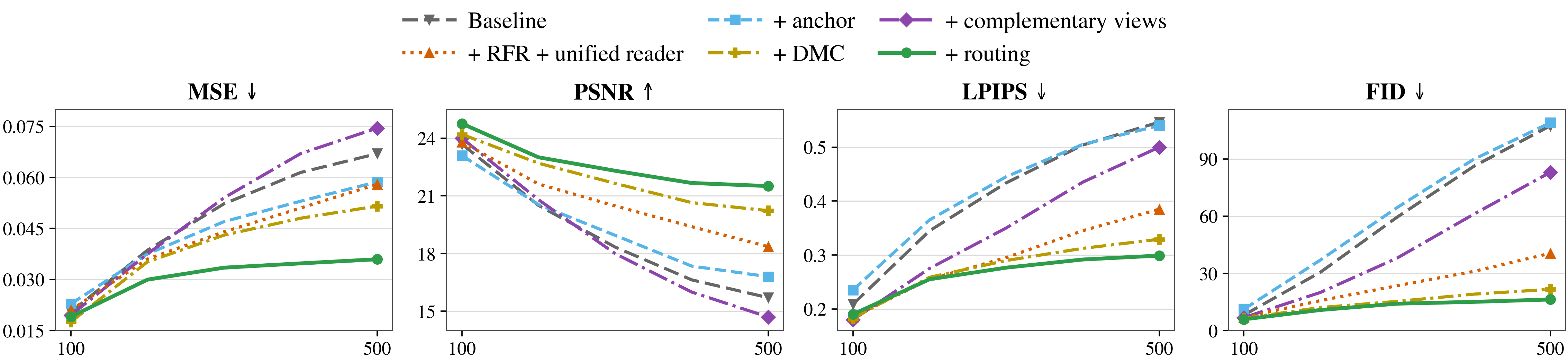}
\caption{\textbf{Component ablations performance over the 500-frame rollout.} We compare component ablations starting from WorldMem over five consecutive 100-frame bins.}
    \label{fig:minecraft_component_ablation_horizon}
\end{figure}

\paragraph{Component ablations across the rollout.}
Figure~\ref{fig:minecraft_component_ablation_horizon} compares component combinations starting from WorldMem. Anchors improve late-horizon MSE and PSNR, while complementary views improve LPIPS and FID. RFR with the unified reader gives more balanced gains, and adding DMC and routing further reduces degradation. The full model performs best on all four metrics in the final bin.

\noindent\textbf{Memory budget robustness.}
We further test whether the gains of W$^4$Mem depend on the default eight-frame external-memory budget.
We halve the budget to four frames while preserving the same $1{:}2{:}1$ allocation across anchors, complementary views, and revisits. As shown in Table~\ref{tab:memory_budget}, W$^4$Mem consistently outperforms WorldMem under both memory budgets.
With only four memory frames, W$^4$Mem remains close to its eight-frame performance across all four metrics, showing that the improvement does not rely on a larger memory capacity but on how the available memory is selected and used.

\begin{table}[ht]
  \centering
  \small
  \setlength{\tabcolsep}{6pt}
  \renewcommand{\arraystretch}{1.08}
  \caption{\textbf{Memory-budget robustness on Minecraft.}
  We compare WorldMem and W$^4$Mem using four and eight external-memory frames.
  W$^4$Mem allocates the budgets as $(1,2,1)$ and $(2,4,2)$ anchors, complementary views, and revisits, respectively.
  Best values under each budget are bolded.}
  \label{tab:memory_budget}
  \begin{tabular}{llcccc}
    \toprule
    \textbf{Memory budget} & \textbf{Method} & \textbf{MSE $\downarrow$} & \textbf{PSNR $\uparrow$} & \textbf{LPIPS $\downarrow$} & \textbf{FID $\downarrow$} \\
    \midrule
    \multirow{2}{*}{\textbf{4 frames}} & WorldMem & 0.0662 & 16.91 & 0.5159 & 84.57 \\
    & \oc \textbf{W$^4$Mem (Ours)} & \oc \textbf{0.0317} & \oc \textbf{22.62} & \oc \textbf{0.2606} & \oc \textbf{10.78} \\
    \midrule
    \multirow{2}{*}{\textbf{8 frames}} & WorldMem & 0.0479 & 18.97 & 0.4074 & 50.25 \\
    & \oc \textbf{W$^4$Mem (Ours)} & \oc \textbf{0.0306} & \oc \textbf{22.65} & \oc \textbf{0.2624} & \oc \textbf{9.02} \\
    \bottomrule
  \end{tabular}
\end{table}

\paragraph{Routing granularity during training.}
As in WorldMem, memory is retrieved once per eight-frame target pack during training, using the camera pose of the last frame of the pack. These memory frames pass through the spatial and temporal attention layers together with the targets, so retrieving a separate memory set for every target would put eight times as many memory frames through these layers and make training much more expensive. With one memory set per pack, the routing gate is set once from the mean target timestep of the pack, while the eight targets draw their timesteps independently. At inference, all frames that are denoised together share the current DDIM timestep, so the pack-mean gate and a per-target gate coincide. To quantify the difference during training and inference time, we simulate two million training packs with the exact training sampler. For 62.4\% of the targets, the side of $t_{\mathrm{route}}=500$ on which the target timestep falls agrees with the gate of its pack, so only 37.6\% of the targets receive the opposite decision. Training therefore teaches a soft, stage-biased exposure to each role with a role-dependent corruption level.

A shared memory set does not require a shared gate, since each target can read the shared memory through a gate set by its own timestep. We therefore train this per-target variant from scratch and keep one DMC bound for all roles. As shown in Table~\ref{tab:routing_gate}, the per-target gate is almost same with our pack-mean gate on all four metrics. It still outperforms training without routing on all four metrics, so assigning roles to denoising stages helps under either gate.

\begin{table}[t]
\caption{\textbf{Routing gate during training on Minecraft.} Pack mean sets one gate per target pack from its mean timestep, and per target sets the gate of each target from its own timestep. At inference, every routed variant gates by the current DDIM timestep. Best values are bolded.}
\label{tab:routing_gate}
\centering
\small
\begin{tabular}{llcccc}
\toprule
Variant & Training gate & MSE~$\downarrow$ & PSNR~$\uparrow$ & LPIPS~$\downarrow$ & FID~$\downarrow$ \\
\midrule
Reversed routing        & pack mean, reversed roles & 0.03568          & 21.25          & 0.3089          & 13.31 \\
No routing              & none                      & 0.03906          & 21.89          & 0.2745          & 11.05 \\
Per-target gate         & per target                & 0.03250          & 22.27          & 0.2713          & 10.39 \\
\rowcolor{oursrow}\textbf{W$^4$Mem (Ours)} & pack mean                 & \textbf{0.03063} & \textbf{22.65} & \textbf{0.2624} & \textbf{9.02} \\
\bottomrule
\end{tabular}
\end{table}

\paragraph{Revisit consistency.}
We evaluate whether generated content remains consistent when returning to a previously generated viewpoint. For each qualifying pair $(s,t)$, where $s<t$, we compute
\begin{equation}
\mathrm{RC}_{\mathrm{self}}(s,t) = \cos\!\left(f(\hat{I}_t), f(\hat{I}_s)\right),
\qquad
\mathrm{RC}_{\mathrm{GT}}(s,t) = \cos\!\left(f(\hat{I}_t), f(I_s^{\mathrm{GT}})\right)
\end{equation}
where $f$ extracts the 2048-dimensional Inception-v3 features used for FID, followed by $\ell_2$ normalization. The ground-truth reference is the original image at the earlier matched viewpoint, rather than the ground truth at the current frame. Pairs are selected from camera poses independently of either model, using a shared symmetric FOV frustum-coverage. We require a temporal separation of at least 100 frames and an intervening departure lasting at least 10 consecutive frames with overlap at most $0.2$, excluding stationary-view continuation. Each target is paired with its highest-overlap eligible earlier frame. We also compute LPIPS on the same pairs,
\begin{equation}
\mathrm{LPIPS}_{\text{self}}(s,t) = \mathrm{LPIPS}\big(\hat I_t, \hat I_s\big),
\qquad
\mathrm{LPIPS}_{\text{GT}}(s,t) = \mathrm{LPIPS}\big(\hat I_t, I_s^{\text{GT}}\big),
\end{equation}
which is more sensitive to local structure than Inception features. Matched views overlap strongly but are not identical, so LPIPS also reflects some viewpoint difference; the pairs are the same for both methods.
As shown in Table~\ref{tab:revisit_consistency}, W$^4$Mem improves both self-consistency and agreement with earlier ground-truth observations. At overlap $>0.8$, it raises RC$_{\text{self}}$ and RC$_{\text{GT}}$ by
0.135 and reduces LPIPS$_{\text{self}}$ and LPIPS$_{\text{GT}}$ by 39\%
and 35\%. The gains hold under the stricter $>0.9$ criterion. These results support that W$^4$Mem can better remember previously seen content when revisiting. Evaluating both scores is important because self-consistency alone can reward temporally coherent but inaccurate outputs.

\begin{table}[t]
\caption{\textbf{Revisit consistency comparison on Minecraft.} Inception cosine similarity (RC) and LPIPS between each generated frame and an earlier matched view from the rollout (self) or the ground truth (GT). The FOV overlap thresholds 0.8 and 0.9 yield 191 and 113 eligible clips out of 300, comprising 4,129 and 1,301 frame pairs, respectively.}
\label{tab:revisit_consistency}
\centering
\small
\setlength{\tabcolsep}{4pt}
\begin{tabular}{@{}lcccccccc@{}}
\toprule
 & \multicolumn{4}{c}{FoV overlap $>0.8$} & \multicolumn{4}{c}{FoV overlap $>0.9$} \\
\cmidrule(lr){2-5}\cmidrule(lr){6-9}
Method
 & RC$_{\text{self}}\uparrow$ & RC$_{\text{GT}}\uparrow$
 & LPIPS$_{\text{self}}\downarrow$ & LPIPS$_{\text{GT}}\downarrow$
 & RC$_{\text{self}}\uparrow$ & RC$_{\text{GT}}\uparrow$
 & LPIPS$_{\text{self}}\downarrow$ & LPIPS$_{\text{GT}}\downarrow$ \\
\midrule
WorldMem & 0.7576 & 0.7178 & 0.4169 & 0.4910 & 0.7645 & 0.7190 & 0.4078 & 0.4904 \\
\rowcolor{oursrow}\textbf{W$^4$Mem (Ours)} & \textbf{0.8922} & \textbf{0.8528} & \textbf{0.2527} & \textbf{0.3168}
         & \textbf{0.8985} & \textbf{0.8572} & \textbf{0.2343} & \textbf{0.3079} \\
\bottomrule
\end{tabular}
\end{table}

\begin{figure}[H]
    \centering
    \includegraphics[width=\textwidth]{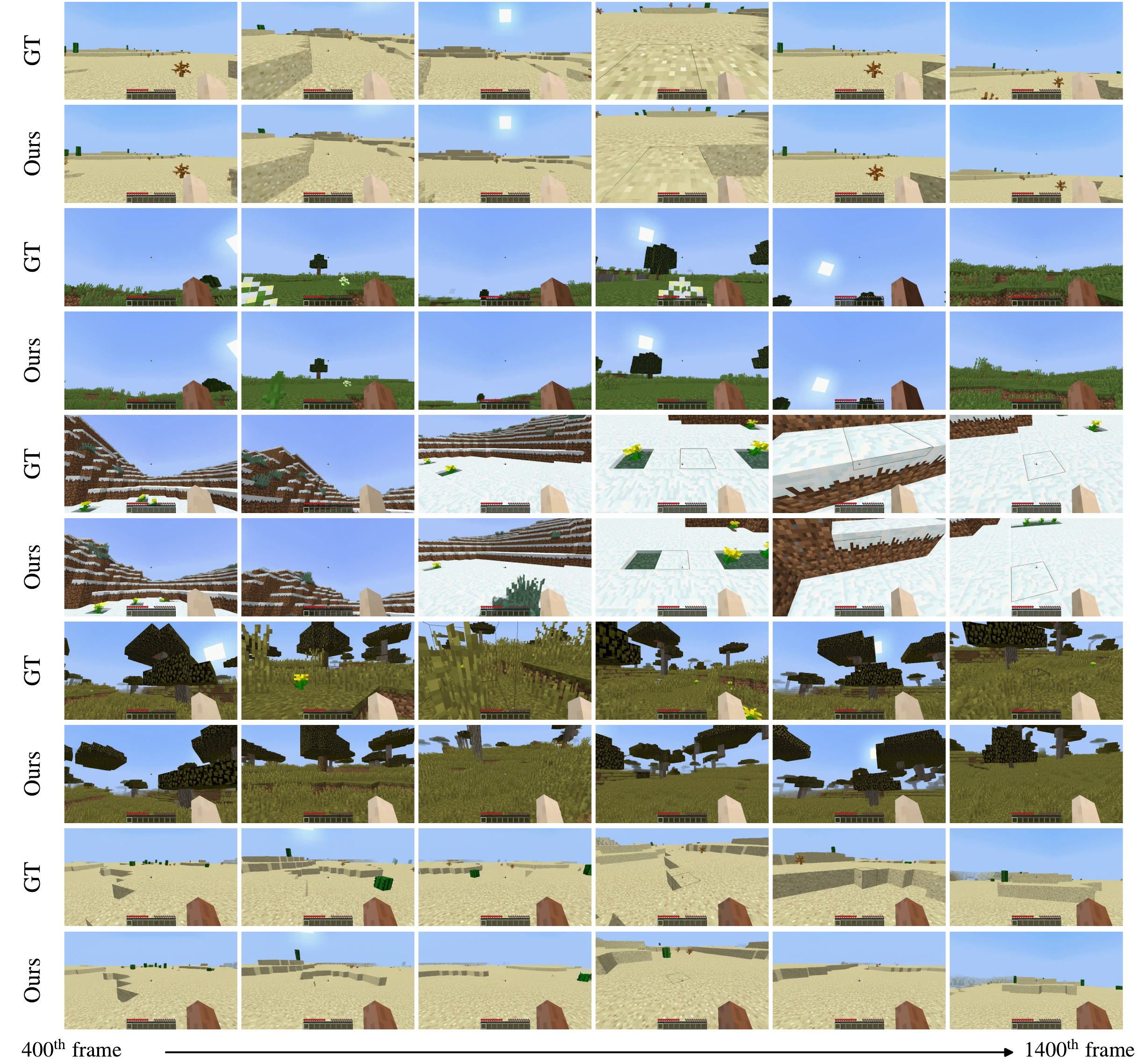}
    \caption{\textbf{Qualitative Results of 1,000-frame long rollouts on Minecraft.} GT and W$^4$Mem generation results from frame 400 to 1400, twice longer than the main evaluation horizon. Even in such a longer-horizon generation test, W$^4$Mem can still keep the terrain type, horizon, and major landmarks generated mostly aligned with GT to the end.}
    \label{fig:minecraft_qualitative_1000}
\end{figure}

\paragraph{Prefix length and revisit consistency.}
The main evaluation follows the protocol of WorldMem and gives every method the same long observed prefix, 600 frames on Minecraft and 100 frames on RealEstate10K. W$^4$Mem does not rely on a long ground-truth history by design, and the 1000-frame rollouts in Figure~\ref{fig:minecraft_qualitative_1000} already start from a 400-frame prefix. In the prefix-length ablation of Table~\ref{tab:prefix}, the 500 evaluated frames, camera poses, actions, and seeds stay the same for every $k$, and both methods see only the $k$ ground-truth prefix frames. At $k=100$, which matches the 100-frame anchor window used in training, W$^4$Mem reaches an FID of 9.37.

Table~\ref{tab:prefix_revisit} separates two kinds of revisit consistency, using the same pair selection as Table~\ref{tab:revisit_consistency}. Agreement with the ground truth improves with $k$ for both methods, because a longer prefix contains more real observations of the places that the camera later returns to. For W$^4$Mem at an FoV overlap above 0.8, $\mathrm{RC}_{\mathrm{GT}}$ rises from 0.833 to 0.853 and $\mathrm{LPIPS}_{\mathrm{GT}}$ falls from 0.354 to 0.317 as $k$ grows from 8 to 600. Self-consistency compares each generated frame with what the model itself generated earlier at the same view. It stays nearly constant for W$^4$Mem, with $\mathrm{RC}_{\mathrm{self}}$ between 0.888 and 0.893 for every $k$, whereas WorldMem loses self-consistency as the prefix shrinks, with $\mathrm{RC}_{\mathrm{self}}$ falling from 0.758 to 0.713. A short prefix therefore limits how much of the true scene W$^4$Mem can recover, but not how consistently it remembers the scene it has generated.

\begin{table}[t]
\caption{\textbf{Revisit consistency with an observed prefix of $k$ frames on Minecraft.} Each generated frame is paired with the earlier frame of highest FoV overlap at least 100 frames before. RC is the Inception cosine similarity to that earlier frame, taken from the generated video for self or from the ground truth for GT, and LPIPS is computed on the same pairs.}
\label{tab:prefix_revisit}
\centering
\small
\setlength{\tabcolsep}{3.5pt}
\resizebox{\linewidth}{!}{%
\begin{tabular}{lccccccccc}
\toprule
 & & \multicolumn{4}{c}{FoV overlap $>0.8$} & \multicolumn{4}{c}{FoV overlap $>0.9$} \\
\cmidrule(lr){3-6}\cmidrule(lr){7-10}
Method & $k$ & $\mathrm{RC}_{\mathrm{self}}\uparrow$ & $\mathrm{RC}_{\mathrm{GT}}\uparrow$ & $\mathrm{LPIPS}_{\mathrm{self}}\downarrow$ & $\mathrm{LPIPS}_{\mathrm{GT}}\downarrow$ & $\mathrm{RC}_{\mathrm{self}}\uparrow$ & $\mathrm{RC}_{\mathrm{GT}}\uparrow$ & $\mathrm{LPIPS}_{\mathrm{self}}\downarrow$ & $\mathrm{LPIPS}_{\mathrm{GT}}\downarrow$ \\
\midrule
\multirow{5}{*}{WorldMem}
 & 8   & 0.7132 & 0.6569 & 0.4945 & 0.6033 & 0.7035 & 0.6494 & 0.4976 & 0.6061 \\
 & 50  & 0.7230 & 0.6735 & 0.4687 & 0.5598 & 0.7301 & 0.6800 & 0.4799 & 0.5681 \\
 & 100 & 0.7260 & 0.6830 & 0.4785 & 0.5557 & 0.7373 & 0.6826 & 0.4698 & 0.5609 \\
 & 300 & 0.7308 & 0.6983 & 0.4543 & 0.5258 & 0.7335 & 0.7055 & 0.4409 & 0.5139 \\
 & 600 & 0.7576 & 0.7178 & 0.4169 & 0.4910 & 0.7645 & 0.7190 & 0.4078 & 0.4904 \\
\midrule
\rowcolor{oursrow} & 8   & 0.8876 & 0.8331 & 0.2583 & 0.3541 & 0.8944 & 0.8342 & 0.2411 & 0.3525 \\
\rowcolor{oursrow} & 50  & 0.8931 & 0.8411 & 0.2512 & 0.3353 & 0.8995 & 0.8437 & 0.2351 & 0.3314 \\
\rowcolor{oursrow} & 100 & 0.8924 & 0.8458 & 0.2525 & 0.3298 & 0.8996 & 0.8519 & 0.2369 & 0.3169 \\
\rowcolor{oursrow} & 300 & 0.8901 & 0.8475 & 0.2548 & 0.3319 & 0.9006 & 0.8537 & 0.2317 & 0.3186 \\
\rowcolor{oursrow}\multirow{-5}{*}{\textbf{W$^4$Mem (Ours)}} & 600 & 0.8922 & 0.8528 & 0.2527 & 0.3168 & 0.8985 & 0.8572 & 0.2343 & 0.3079 \\

\bottomrule
\end{tabular}}
\end{table}

\Needspace{10\baselineskip}
\textbf{Multi-frame generation.}
In the main experiments, we generate one frame per denoising trajectory following WorldMem, so that both methods are compared under the same protocol and memory is retrieved separately for each target frame. When $c$ frames are denoised jointly as a chunk, they share the same DDIM noise level and a single memory set, retrieved once per chunk with the training selection rule. This makes the retrieved context slightly less precise for each individual frame, but it lowers the cost per frame. Table~\ref{tab:chunk} compares the per-frame inference time for chunk sizes $c\in\{1,2,4\}$. Larger chunks reduce the latency roughly in proportion to $c$, and W$^4$Mem remains faster than WorldMem at every chunk size. At $c=4$, W$^4$Mem takes 0.361\,s per frame compared with 0.421\,s for WorldMem, which corresponds to about 2.8 generated frames per second.

\textbf{Equal rollout steps.}
To evaluate generation quality with multi-frame generation, Table~\ref{tab:chunk_long} fixes the number of autoregressive steps at 500, so that a chunk size of $c$ generates $500c$ frames. Every chunk size then takes the same number of autoregressive steps, while larger chunks extend the generated horizon to 1{,}000 and 2{,}000 frames. Under this step-matched horizon, W$^4$Mem outperforms WorldMem on all four metrics for every chunk size. At $c=4$, with 2{,}000 generated frames, W$^4$Mem reaches an MSE of 0.0261 and an FID of 22.73, compared with 0.0415 and 51.63 for WorldMem. Multi-frame generation thus trades fine-grained memory precision for speed, and W$^4$Mem keeps a clear advantage in both speed and long-horizon quality.

\begin{table}[t]
\centering\small
\caption{\textbf{Multi-frame generation speed.} Per-frame inference time on Minecraft. The $c$ frames of a chunk share one DDIM level and one memory retrieval.}
\label{tab:chunk}
\begin{tabular}{ccc}
\toprule
 & \multicolumn{2}{c}{s/frame$\downarrow$} \\
\cmidrule(lr){2-3}
$c$ & WorldMem & \textbf{W$^4$Mem(Ours)} \\
\midrule
1 & 1.787 & \textbf{1.374} \\
2 & 0.843 & \textbf{0.733} \\
4 & 0.421 & \textbf{0.361} \\
\bottomrule
\end{tabular}
\end{table}

\begin{table}[H]
\caption{\textbf{Long-horizon generation with equal rollout steps.} Every run takes 500 rollout steps. One step
generates one chunk of $c$ frames, so a run generates $500c$ frames.}
\label{tab:chunk_long}
\centering
\small
\begin{tabular}{lcccccc}
\toprule
Method & $c$ & Generated frames & MSE~$\downarrow$ & PSNR~$\uparrow$ & LPIPS~$\downarrow$ & FID~$\downarrow$ \\
\midrule
\multirow{3}{*}{WorldMem}
 & 1 & 500      & 0.0479 & 18.97 & 0.407 & 50.25 \\
 & 2 & 1{,}000  & 0.0436 & 18.69 & 0.423 & 57.04 \\
 & 4 & 2{,}000  & 0.0415 & 19.47 & 0.399 & 51.63 \\
\midrule
\rowcolor{oursrow} & 1 & 500      & 0.0306 & 22.65 & 0.262 & 9.02 \\
\rowcolor{oursrow} & 2 & 1{,}000  & 0.0314 & 21.49 & 0.287 & 20.43 \\
\rowcolor{oursrow}\multirow{-3}{*}{\textbf{W$^4$Mem (Ours)}} & 4 & 2{,}000  & 0.0261 & 21.24 & 0.254 & 22.73 \\

\bottomrule
\end{tabular}
\end{table}

\clearpage
\section{Additional Qualitative Results}
\label{app:qualitative}

\begin{figure}[H]
\centering
\includegraphics[width=\textwidth]{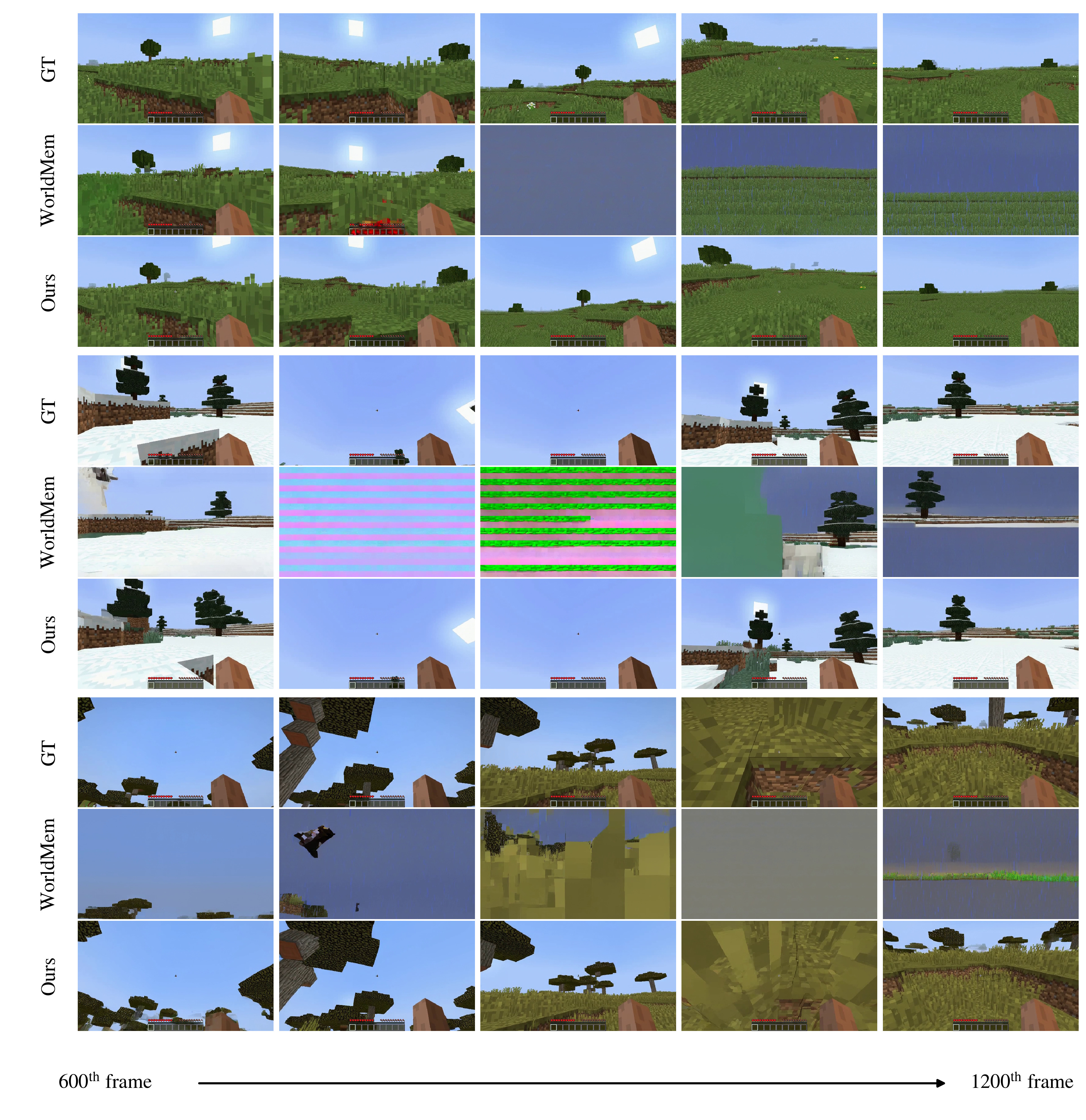}
\caption{\textbf{Additional Qualitative Comparisons on Minecraft.} Three trajectories from frame 600 to 1200. When the camera turns toward the sky or ground and back, WorldMem collapses into blank frames or striped artifacts, while W$^4$Mem restores the original trees and terrain. Compare the last two columns with GT.}
\label{fig:minecraft_qual_extended}
\end{figure}

\clearpage
\vspace*{\fill}

\begin{figure}[H]
    \centering
    \includegraphics[width=\textwidth]
        {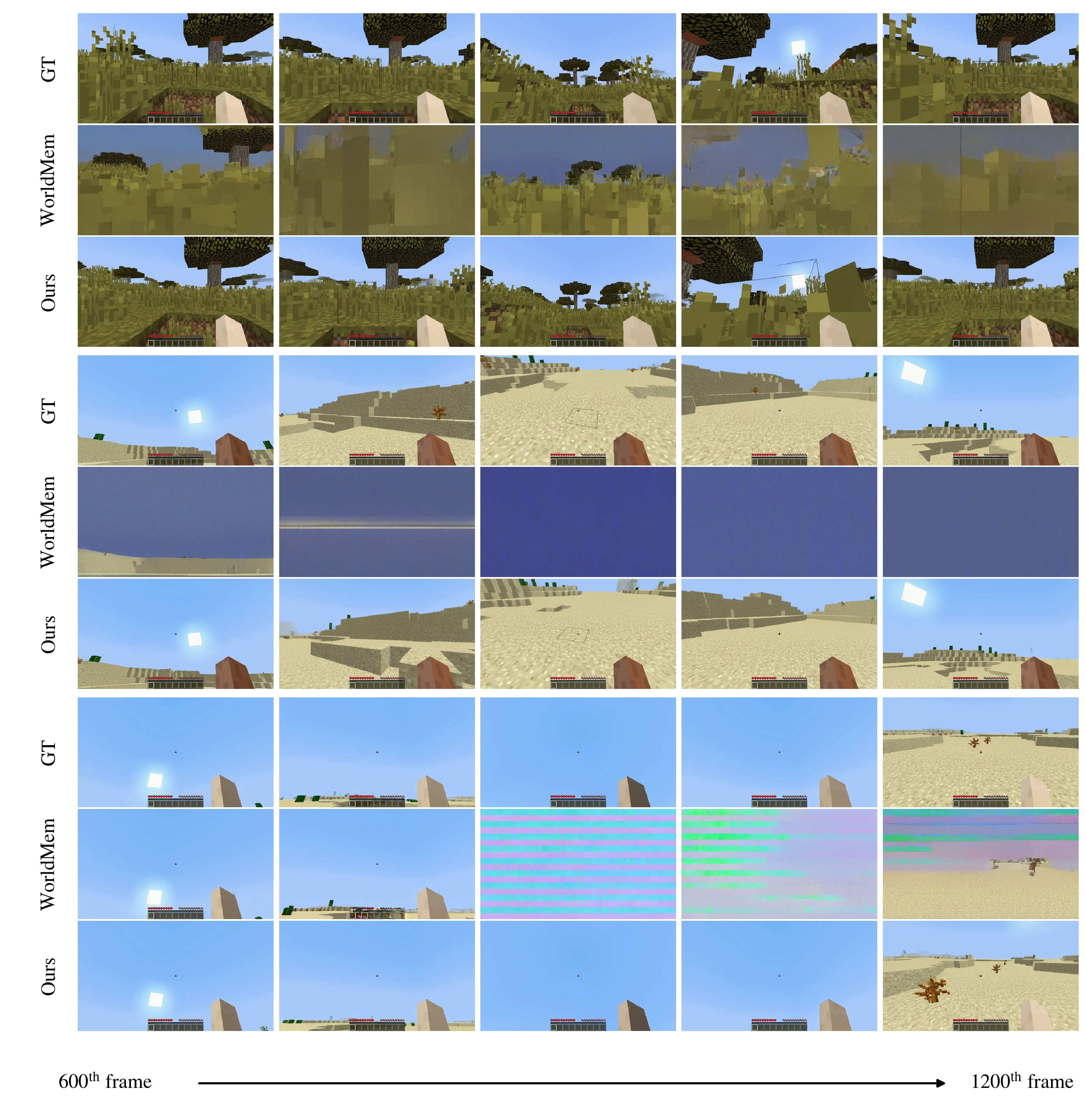}
    \caption{\textbf{Additional Qualitative Comparisons on Minecraft.} Three more trajectories were generated from frame 600 to 1200. WorldMem loses the acacia tree, the sandstone terraces, and eventually the whole scene. In the last example, the camera faces the sky for most of the segment, yet W$^4$Mem still recovers the desert scene, which is consistent with the ground truth when it looks down.}
    \label{fig:minecraft_qual_extended_more}
\end{figure}

\vspace*{\fill}
\clearpage
\vspace*{\fill}

\vspace*{\fill}
\clearpage
\vspace*{\fill}

\begin{figure}[H]
    \centering
    \includegraphics[width=\textwidth]
        {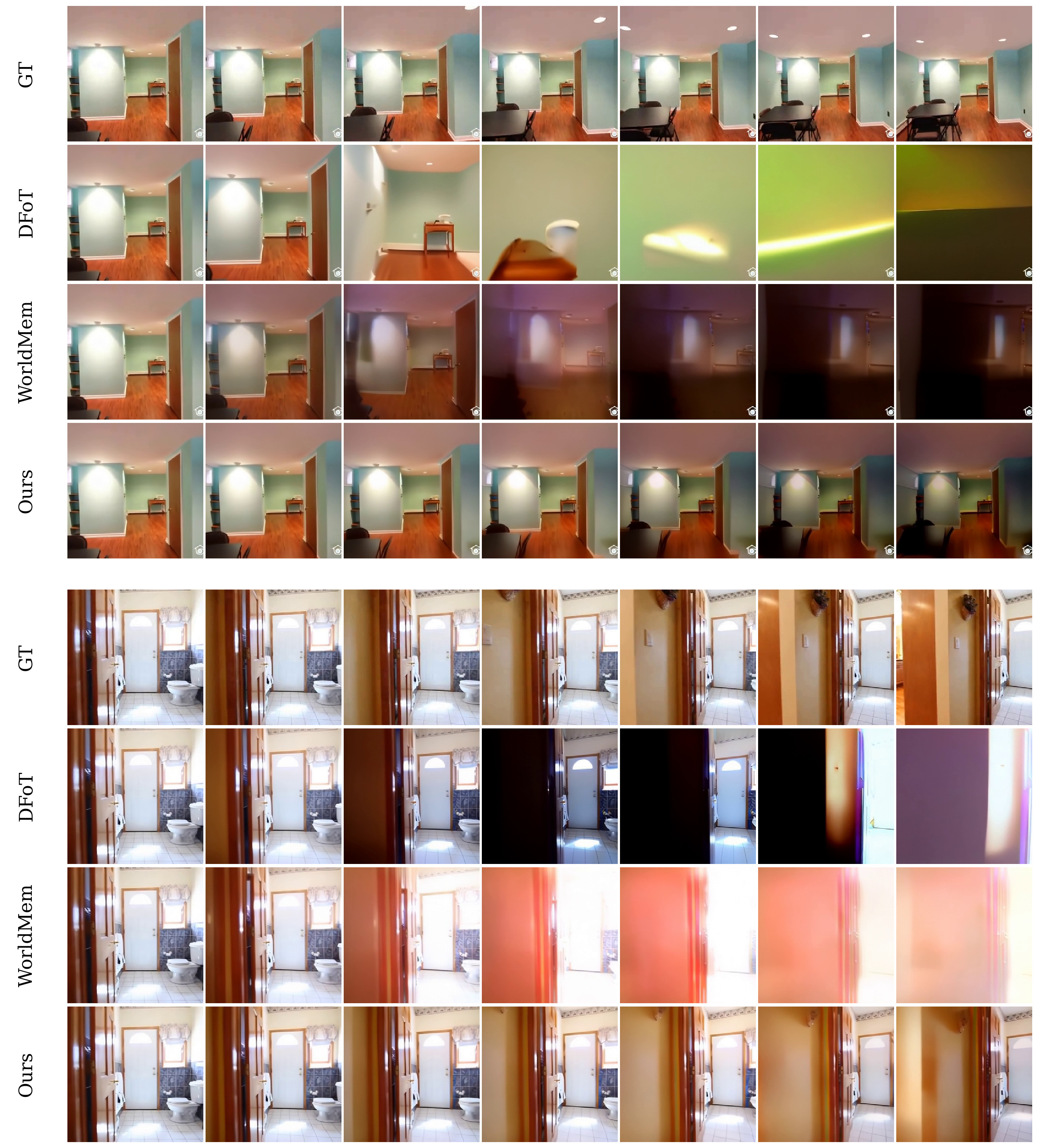}
    \caption{\textbf{Additional Qualitative Comparison Results on RealEstate10K.} DFoT drifts into a different room at the beginning, then goes dark, and WorldMem fades into haze gradually to the end. W$^4$Mem keeps the wall colors, lighting, and door frames, and places the dining table (top) close to its GT position.}
    \label{fig:re10k_qual_s1_s3}
\end{figure}

\vspace*{\fill}
\clearpage
\vspace*{\fill}

\begin{figure}[H]
    \centering
    \includegraphics[width=\textwidth]{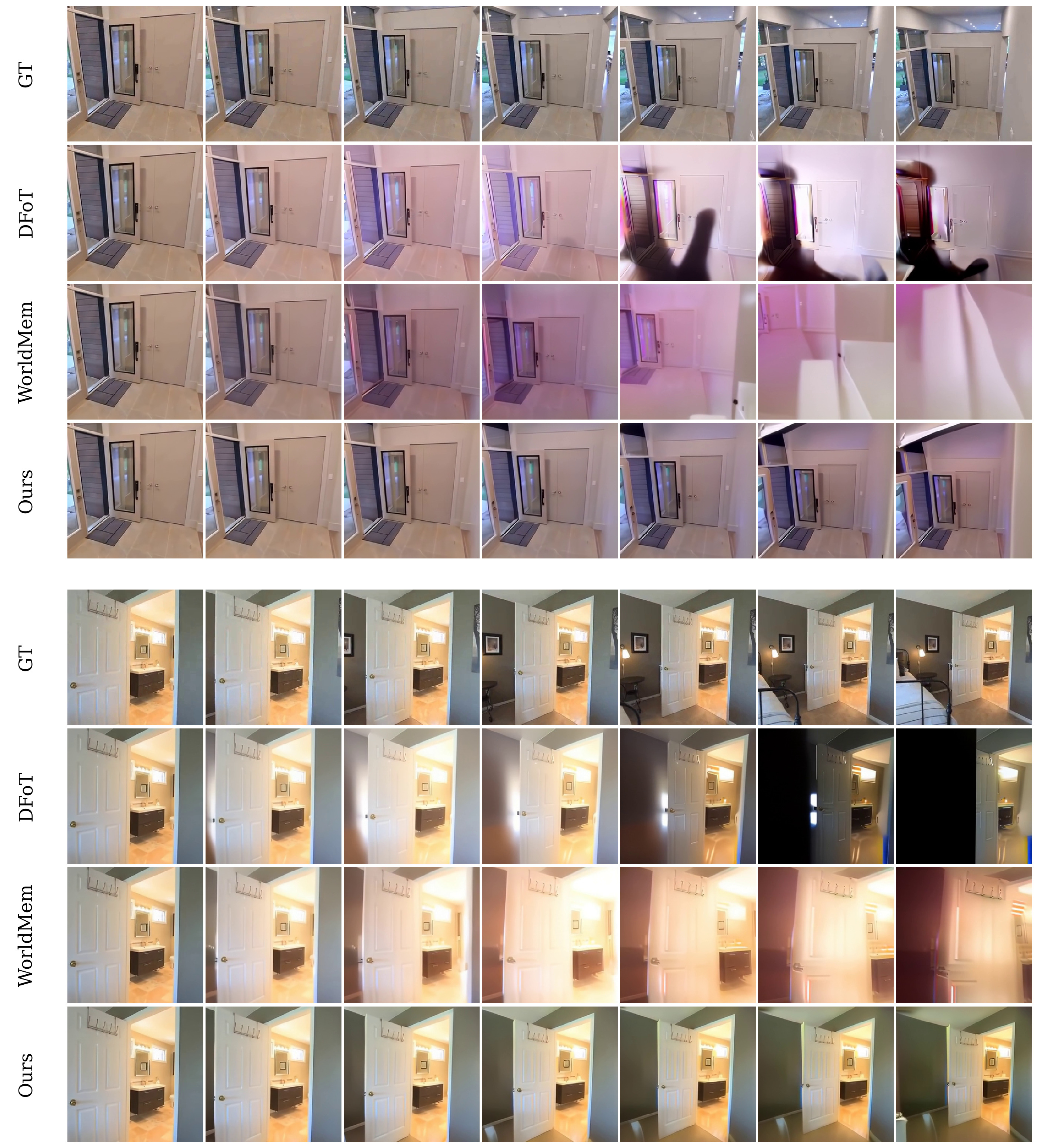}
    \caption{\textbf{Additional Qualitative Comparison Results on RealEstate10K.} DFoT introduces dark artifacts and WorldMem washes both scenes out, while W$^4$Mem preserves the front door and doormat (top) and the bathroom vanity (bottom) throughout the sequence.}
    \label{fig:re10k_qual_s4_s5}
\end{figure}

\vspace*{\fill}
\clearpage
\vspace*{\fill}

\begin{figure}[H]
    \centering
    \includegraphics[width=\textwidth]
        {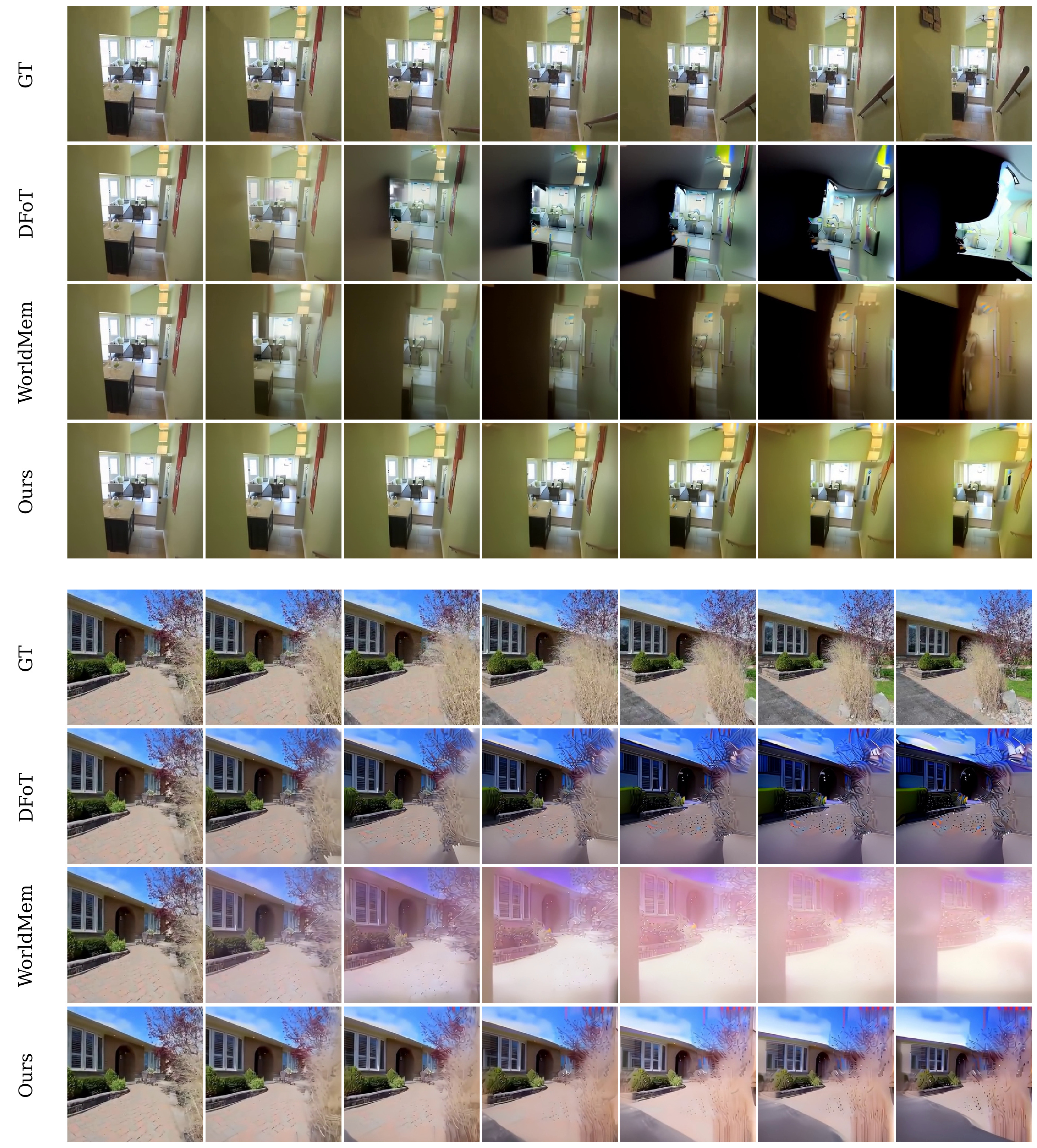}
    \caption{\textbf{Additional Qualitative Comparison Results on RealEstate10K.} In the hallway scene(top), DFoT and WorldMem darken until the room is barely visible. In the outdoor scene (bottom), DFoT shifts colors and WorldMem fades to pink, while W$^4$Mem keeps the facade, path, and grass in place.}
    \label{fig:re10k_qual_s6_s7}
\end{figure}

\vspace*{\fill}
\clearpage

\end{document}